\PassOptionsToPackage{unicode}{hyperref}
\PassOptionsToPackage{hyphens}{url}
\documentclass[
]{article}
\usepackage{amsmath,amssymb}
\usepackage{iftex}
\ifPDFTeX
  \usepackage[T1]{fontenc}
  \usepackage[utf8]{inputenc}
  \usepackage{textcomp} 
\else 
  \usepackage{unicode-math} 
  \defaultfontfeatures{Scale=MatchLowercase}
  \defaultfontfeatures[\rmfamily]{Ligatures=TeX,Scale=1}
\fi
\usepackage{lmodern}
\ifPDFTeX\else
\fi
\IfFileExists{upquote.sty}{\usepackage{upquote}}{}
\IfFileExists{microtype.sty}{
  \usepackage[]{microtype}
  \UseMicrotypeSet[protrusion]{basicmath} 
}{}
\makeatletter
\@ifundefined{KOMAClassName}{
  \IfFileExists{parskip.sty}{%
    \usepackage{parskip}
  }{
    \setlength{\parindent}{0pt}
    \setlength{\parskip}{6pt plus 2pt minus 1pt}}
}{
  \KOMAoptions{parskip=half}}
\makeatother
\usepackage{xcolor}
\usepackage[margin=0.8in]{geometry}
\usepackage{longtable,booktabs,array}
\usepackage{calc} 
\usepackage{etoolbox}
\makeatletter
\patchcmd\longtable{\par}{\if@noskipsec\mbox{}\fi\par}{}{}
\makeatother
\IfFileExists{footnotehyper.sty}{\usepackage{footnotehyper}}{\usepackage{footnote}}
\makesavenoteenv{longtable}
\usepackage{graphicx}
\makeatletter
\def\maxwidth{\ifdim\Gin@nat@width>\linewidth\linewidth\else\Gin@nat@width\fi}
\def\maxheight{\ifdim\Gin@nat@height>\textheight\textheight\else\Gin@nat@height\fi}
\makeatother
\setkeys{Gin}{width=\maxwidth,height=\maxheight,keepaspectratio}
\makeatletter
\def\fps@figure{htbp}
\makeatother
\newcommand{\ul}[1]{#1}
\ifLuaTeX
  \usepackage{selnolig}  
\fi
\usepackage{bookmark}
\IfFileExists{xurl.sty}{\usepackage{xurl}}{} 
\hypersetup{
  hidelinks,
  pdftitle={QDMAC: Query-Distribution Mask-Aligned Context for TabPFN},
  pdfauthor={Sesank Vardhan Arepalli, Ujval Irrinki, Rakesh Kumar Surapani, Arun Morampudi, and Praveena Padi},
  pdfcreator={LaTeX via pandoc}}

\author{}
\date{}

\begin{document}

\begin{center}\LARGE\bfseries QDMAC: Query-Distribution Mask-Aligned Context for TabPFN\end{center}

Sesank Vardhan Arepalli\textsuperscript{1}\href{https://orcid.org/0009-0005-1073-4758}{\includegraphics[width=0.13889in,height=0.13889in]{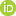}}, Ujval Irrinki\textsuperscript{1}\href{https://orcid.org/0009-0002-8869-4870}{\includegraphics[width=0.13889in,height=0.13889in]{figures/media/image1.png}}, Rakesh Kumar Surapani\textsuperscript{1}\href{https://orcid.org/0009-0006-1871-6623}{\includegraphics[width=0.13889in,height=0.13889in]{figures/media/image1.png}}, Arun Morampudi\textsuperscript{2}\href{https://orcid.org/0009-0000-5771-2998}{\includegraphics[width=0.13889in,height=0.13889in]{figures/media/image1.png}}, and Praveena Padi\textsuperscript{3,*}\href{https://orcid.org/0009-0008-5777-2411}{\includegraphics[width=0.13889in,height=0.13889in]{figures/media/image1.png}}

\textsuperscript{1} Amazon Web Services, Austin, Texas, USA

\textsuperscript{2} Waystar Technologies Inc, Atlanta, Georgia, USA

\textsuperscript{3} Georgia Institute of Technology, Atlanta, Georgia, USA

*Correspondence: Praveena Padi, \href{mailto:ppadi7@gatech.edu}{\ul{ppadi7@gatech.edu}}

\subsection{Abstract}\label{abstract}

Tabular foundation models accept missing values, but their labeled context may remain fully observed when deployment batches have unavailable feature panels. We introduce the Query-Distribution Mask-Aligned Context (QDMAC), a training-free tabular prior-data-fitted network (TabPFN) transformation that aligns context masks with an unlabeled query batch. QDMAC uses query masks but never query values or labels, assigns masks within label strata to avoid label shortcuts, and requires one TabPFN call. Under heterogeneous panel dropout, QDMAC reduced log loss relative to native TabPFN on seven of eight datasets in a frozen confirmatory study (median gain 0.0491 nats; two-sided exact Wilcoxon \emph{p} = 0.0234). A separately frozen independent-dataset replication study reproduced the result on 15 datasets from OpenML Curated Classification 2018 (OpenML-CC18): 12 of 15 gains were positive (median 0.0308 nats; \emph{p} = 0.0103). A supporting claim that QDMAC recovered more than half of the improvement from a multi-call mask-matched comparator was not supported. Exploratorily, QDMAC outperformed median/mode, nearest-neighbour, and chained-equations imputation, and random context masking captured only part of its gain. A post-hoc analysis showed that panel construction depends on the arbitrary integer coding of multi-level nominal features, and the replication test loses significance on the subset of datasets free of them. Matching context missingness to the query-mask distribution can improve TabPFN probabilistic predictions under the tested regime without model training or query content access. The evidence does not establish universal robustness, superiority to tuned conventional learners, or benefits when query masks are unavailable.

\textbf{Keywords:} TabPFN; tabular foundation models; in-context learning; missing data; panel dropout; transductive learning

\subsection{1. Introduction}\label{introduction}

Tabular prediction remains central to scientific and operational decision-making; however, it presents a difficult mixture of feature types, scales, sample sizes, and data quality problems. Gradient-boosted systems, such as XGBoost, LightGBM, and CatBoost, are durable reference methods {[}\hyperref[_Ref1]{1}--\hyperref[_Ref3]{3}{]}. Specialized neural architectures include attentive feature selection in TabNet {[}\hyperref[_Ref4]{4}{]}, transformer-based models {[}\hyperref[_Ref5]{5}{]}, and retrieval-augmented prediction in TabR {[}\hyperref[_Ref6]{6}{]}. Broad comparisons nevertheless show that no architecture dominates across all tabular regimes and that boosted trees remain unusually competitive on many medium-sized datasets {[}\hyperref[_Ref7]{7}--\hyperref[_Ref10]{10}{]}.

Prior-Data Fitted Networks offer a different approach: a transformer is trained offline on synthetic tasks to approximate inference for new datasets without updating its parameters {[}\hyperref[_Ref11]{11}{]}. The Tabular Prior-Data Fitted Network (TabPFN) specializes this idea to tabular classification by receiving labeled context and unlabeled query examples together at inference time {[}\hyperref[_Ref12]{12}{]}. Its newer generations substantially expand the range of supported dataset sizes and feature types and natively represent missing values {[}\hyperref[_Ref13]{13},\hyperref[_Ref14]{14}{]}. Related efforts have adapted pretrained language models to tabular prediction {[}\hyperref[_Ref15]{15}{]}, tuned pretrained tabular models to new datasets {[}\hyperref[_Ref16]{16}{]}, and scaled tabular in-context learning {[}\hyperref[_Ref17]{17}{]}. These developments make context construction, not only parameter fitting, a consequential part of the prediction pipeline.

Native missing-value support does not remove all deployment mismatches. Consider a model whose labeled context was collected with a complete laboratory panel, whereas the current prediction batch comes from sites where different groups of measurements are unavailable for different records. TabPFN sees the missing entries of each query; however, the availability patterns represented by its labeled context can differ significantly from those in the query batch. This is a context-distribution mismatch specific to in-context prediction: the model is asked to interpret incomplete query rows using labeled examples whose observation process is not representative of the current batch.

Missing-data methods depend on assumptions about how observations become unavailable, which are classically distinguished as missing completely at random, missing at random, and missing not at random {[}\hyperref[_Ref18]{18}{]}. Established completion strategies include chained equations {[}\hyperref[_Ref19]{19}{]}, low-rank matrix completion {[}\hyperref[_Ref20]{20}{]}, and nonparametric missForest {[}\hyperref[_Ref21]{21}{]}. Learned imputers include variational methods for arbitrary conditioning and heterogeneous data {[}\hyperref[_Ref22]{22}--\hyperref[_Ref24]{24}{]}, adversarial imputation {[}\hyperref[_Ref25]{25}{]}, optimal transport imputation {[}\hyperref[_Ref26]{26}{]}, and automated method selection and ensembling {[}\hyperref[_Ref27]{27}{]}. Methods such as not-MIWAE explicitly model non-ignorable missingness {[}\hyperref[_Ref28]{28}{]}, whereas supervised approaches can incorporate missingness in the predictor rather than reconstruct every absent value {[}\hyperref[_Ref29]{29},\hyperref[_Ref30]{30}{]}.

Recent studies have also exploited masked pre-training and empirical missing patterns. ReMasker uses re-masking with a masked autoencoder {[}\hyperref[_Ref31]{31}{]}, CACTI derives copy masks from observed missingness while using a semantic feature context {[}\hyperref[_Ref32]{32}{]}, and TabImpute uses a pretrained transformer for zero-shot imputation across multiple missingness patterns {[}\hyperref[_Ref33]{33}{]}. Papastergios and Gounaris {[}\hyperref[_Ref34]{34}{]} studied how several data errors affect TabPFN and found that imperfect context data can alter representations and predictions. Together, these studies frame missingness as both a data-completion and a predictive-distribution problem. However, they do not answer the narrow question considered here: can the observed distribution of query availability masks be used to construct a more relevant labeled prompt for a fixed TabPFN classifier?

Adaptive Data Augmentation over Missing Data (DAGAN) is particularly relevant because it learns a target missingness distribution and modifies the source data to reduce the train-test mismatch {[}\hyperref[_Ref35]{35}{]}. DAGAN uses learned generative models and model retraining techniques. Our proposal is more restricted: it is deterministic conditional on a seed, makes no parameter updates, does not generate feature values, and transforms only the labeled context supplied to TabPFN. Therefore, we make no claim to introduce mask-distribution adaptation in general. The contribution examined here is its specialization to a pretrained in-context tabular classifier and its single-call construction.

At a broader level, this context mismatch belongs to the family of train--test distribution shifts {[}\hyperref[_Ref36]{36}{]}, for which importance weighting is a classical response under covariate shift {[}\hyperref[_Ref37]{37}{]}. Test-time training and entropy minimization methods adapt model parameters using unlabeled target observations {[}\hyperref[_Ref38]{38},\hyperref[_Ref39]{39}{]}. Two recent lines of work adapt tabular in-context learners at test time without touching their weights, and both are close enough in spirit to require separation from the present proposal. DistPFN rescales TabPFN\textquotesingle s output class probabilities to counteract label shift, leaving the context itself untouched {[}\hyperref[_Ref40]{40}{]}. Context-sampling studies ask which labeled rows should enter the prompt at all, comparing selection rules such as k-means and farthest-point sampling against uniform sampling {[}\hyperref[_Ref41]{41}{]}. QDMAC operates on a third axis: it keeps every context row and its label, adjusts no output probability, and changes only which feature entries of those rows are visible. The method introduced below therefore leaves the pretrained model fixed and uses only query availability metadata to change the labeled context. This distinction limits the scope of the method but also preserves a one-call inference workflow without optimization during deployment.

We introduce the Query-Distribution Mask-Aligned Context (QDMAC). Given a batch of query availability masks, QDMAC reproduces their empirical distribution among labeled context rows, separately within each class, and combines the assigned masks with any naturally missing context entries. The query values and labels were excluded from the transformation. The resulting mixed-mask context and original masked query batch were submitted in one standard TabPFN call.

This study posed two prespecified questions. The primary claim (C1) is that QDMAC improves the dataset-level log loss relative to the native TabPFN under a heterogeneous blockwise panel dropout. Supporting claim (C2) asks whether QDMAC recovers the majority of the native-to-mask-matched-deletion log-loss gap. After the original outcomes were known, we designed a separately frozen replication study to test whether C1 held on 15 additional datasets; its roster, seeds, methods, and decision rules were frozen before its predictive outcomes. The main findings were that C1 was supported in the original cohort and reproduced in the replication cohort, whereas C2 was not supported. Both cohorts draw on OpenML classification data and share one codebase, model, and synthetic intervention, so the second study is an independent-dataset replication rather than external validation in the multi-institutional sense. Additional baseline comparisons and robustness checks are explicitly exploratory or post hoc.

\subsection{2. Materials and Methods}\label{materials-and-methods}

\subsubsection{2.1 Study design and evidence hierarchy}\label{study-design-and-evidence-hierarchy}

The investigation comprised development validation, an eight-dataset confirmatory study, and a 15-dataset independent-dataset replication study. Development datasets were used only to check implementation utility and diagnostics and were excluded from the confirmatory evidence. The initial confirmatory protocol froze its datasets, seeds, missingness generator, methods, primary metrics, statistical units, and decision rules before confirmatory execution. Following the completion of that study, including the knowledge that C1 was supported and C2 was not, a strengthening study was written and frozen before any new native or QDMAC prediction was generated. Its purpose was limited to replicating C1. We report the two cohorts separately and perform no post-hoc pooled hypothesis tests.

Within each dataset, five seeded stratified train-query splits were repeated to stabilize the dataset-level estimate. These were not independent replications. Therefore, all inferential tests use the dataset rather than the split as the unit of analysis.

\subsubsection{2.2 Datasets}\label{datasets}

All 23 confirmatory or replication datasets were obtained from OpenML, a platform for versioned and reproducible machine learning data and experiments {[}\hyperref[_Ref42]{42}{]}, including datasets in the OpenML Curated Classification 2018 (OpenML-CC18) suite {[}\hyperref[_Ref43]{43}{]}. The initial roster contained eight frozen classification datasets spanning 569--5,620 rows, 20--216 features, and 2--10 classes (Table 1). Five were fixed in the initial design, and three were admitted from OpenML-CC18 using structural and label-free checks. Two of the latter are digit-recognition datasets; therefore, the initial roster is not a random or domain-balanced sample.

The replication roster was selected algorithmically from OpenML-CC18 prior to the predictive inference. We enumerated unique dataset identifiers (IDs) in ascending order, excluded the original roster and the development-only datasets of the University of California, Irvine (UCI) Chronic Kidney Disease (OpenML ID 336), vehicle (OpenML ID 54), and ozone-level-8hr (OpenML ID 1487), and separately excluded steel-plates-fault (OpenML ID 1504) because the retained fault-indicator features reconstructed its target. We then required 300--6,000 rows, 10--500 features, 2--10 classes, and at least 2\% of rows in every class; rejected exact target copies, complements, label bijections, and duplicate target sequences; and required valid splits and non-degenerate five-panel partitions for all the replication seeds. The first 15 candidates passing these rules were admitted without a fallback or performance-dependent replacement. This process produced datasets spanning 522--5,456 rows, 10--500 features, and 2--10 classes (Table 1).

\textbf{Table 1} Dataset rosters

\begin{longtable}[]{@{}
  >{\raggedright\arraybackslash}p{(\columnwidth - 12\tabcolsep) * \real{0.1547}}
  >{\raggedright\arraybackslash}p{(\columnwidth - 12\tabcolsep) * \real{0.2630}}
  >{\raggedright\arraybackslash}p{(\columnwidth - 12\tabcolsep) * \real{0.1291}}
  >{\raggedright\arraybackslash}p{(\columnwidth - 12\tabcolsep) * \real{0.1113}}
  >{\raggedright\arraybackslash}p{(\columnwidth - 12\tabcolsep) * \real{0.1083}}
  >{\raggedright\arraybackslash}p{(\columnwidth - 12\tabcolsep) * \real{0.1221}}
  >{\raggedright\arraybackslash}p{(\columnwidth - 12\tabcolsep) * \real{0.1114}}@{}}
\toprule\noalign{}
\begin{minipage}[b]{\linewidth}\raggedright
\textbf{Cohort}
\end{minipage} & \begin{minipage}[b]{\linewidth}\raggedright
\textbf{Dataset}
\end{minipage} & \begin{minipage}[b]{\linewidth}\raggedright
\textbf{OpenML ID}
\end{minipage} & \begin{minipage}[b]{\linewidth}\raggedright
\textbf{Version}
\end{minipage} & \begin{minipage}[b]{\linewidth}\raggedright
\textbf{Rows}
\end{minipage} & \begin{minipage}[b]{\linewidth}\raggedright
\textbf{Features}
\end{minipage} & \begin{minipage}[b]{\linewidth}\raggedright
\textbf{Classes}
\end{minipage} \\
\midrule\noalign{}
\endhead
\bottomrule\noalign{}
\endlastfoot
Original & credit-g & 31 & 1 & 1,000 & 20 & 2 \\
Original & qsar-biodeg & 1494 & 1 & 1,055 & 41 & 2 \\
Original & spambase & 44 & 1 & 4,601 & 57 & 2 \\
Original & churn & 40701 & 1 & 5,000 & 20 & 2 \\
Original & wdbc & 1510 & 1 & 569 & 30 & 2 \\
Original & kr-vs-kp & 3 & 1 & 3,196 & 36 & 2 \\
Original & mfeat-factors & 12 & 1 & 2,000 & 216 & 10 \\
Original & optdigits & 28 & 1 & 5,620 & 64 & 10 \\
Replication & credit-approval & 29 & 1 & 690 & 15 & 2 \\
Replication & sick & 38 & 1 & 3,772 & 29 & 2 \\
Replication & splice & 46 & 1 & 3,190 & 60 & 3 \\
Replication & eucalyptus & 188 & 1 & 736 & 19 & 5 \\
Replication & analcatdata\_authorship & 458 & 1 & 841 & 70 & 4 \\
Replication & pc4 & 1049 & 1 & 1,458 & 37 & 2 \\
Replication & pc3 & 1050 & 1 & 1,563 & 37 & 2 \\
Replication & kc2 & 1063 & 1 & 522 & 21 & 2 \\
Replication & kc1 & 1067 & 1 & 2,109 & 21 & 2 \\
Replication & pc1 & 1068 & 1 & 1,109 & 21 & 2 \\
Replication & ilpd & 1480 & 1 & 583 & 10 & 2 \\
Replication & madelon & 1485 & 1 & 2,600 & 500 & 2 \\
Replication & wall-robot-navigation & 1497 & 1 & 5,456 & 24 & 4 \\
Replication & semeion & 1501 & 1 & 1,593 & 256 & 10 \\
Replication & cylinder-bands & 6332 & 2 & 540 & 37 & 2 \\
\end{longtable}

\subsubsection{2.3 Splits, preprocessing, and feature panels}\label{splits-preprocessing-and-feature-panels}

Each dataset was divided using a stratified 75/25 context-query split. Original-study seeds were 10--14, and replication seeds were 20--24. Categorical columns were integer-coded from the context split alone: the distinct non-null context levels were sorted and mapped to \(0,\ldots,k - 1\), and a query level never seen in the context was mapped to missing rather than to a new code, so categorical cardinality could not grow between fits. Numeric values were retained unchanged. All panel construction and context-fit preprocessing were confined to context splits. The indices of all columns typed as categorical were supplied to TabPFN through its categorical\_features\_indices argument before every fit, so the model was told which coded columns to treat as categorical rather than being left to infer this.

To represent groups of measurements that may become jointly unavailable, features were partitioned into five panels separately for every dataset and split. Pairwise feature distances were calculated as one minus the absolute Spearman rank correlation {[}\hyperref[_Ref44]{44}{]} using the context data. Average-linkage hierarchical clustering {[}\hyperref[_Ref45]{45}{]} produced five groups, followed by the deterministic repair of singleton panels so that every panel contained at least two features. The partition was required to have a greater mean absolute within-panel than cross-panel correlation in the replication screening. These panels are statistical proxies for measurement bundles and not expert-defined clinical or operational panels.

Applying a rank correlation to integer-coded categorical columns has a known weakness that deserves explicit statement, because panel construction defines the experimental intervention rather than merely preprocessing it. For a binary or constant nominal column the absolute Spearman correlation is invariant to which level receives which code, so those columns are unaffected. For a nominal column with three or more levels the sorted-vocabulary code order is arbitrary, and a different order can change the pairwise distances and hence the partition. A mixed-type association measure --- Spearman for numeric pairs, Cramér\textquotesingle s V or a comparable nominal measure for categorical pairs, and a correlation ratio or mutual information for mixed pairs --- would remove this arbitrariness and is the right design for future work. Because the frozen protocol could not be changed after the fact, we instead quantified the exposure post hoc by rerunning panel construction under randomly relabeled nominal codes; Section 3.6 reports the result, which is not reassuring for the subset of datasets that carry multi-level nominal features.

\subsubsection{2.4 Heterogeneous panel dropout}\label{heterogeneous-panel-dropout}

Artificial missingness was applied only to the query rows. For every query row, the number of unavailable panels was sampled uniformly from \{1, 2, 3\}, after which that number of panels were sampled without replacement. All features in the selected panels were replaced with missing values. Consequently, the query rows within one batch can have different mask signatures. Throughout this article, the mask signature of a row is defined as the set of panels made artificially unavailable for that row, and nothing else. Entries that were already missing in the source data are retained in the model input but do not enter the signature, and partial natural missingness inside a panel neither creates a new signature nor completes an existing one. Five panels and one-to-three masked panels therefore allow exactly 25 distinct non-empty signatures; this count refers to possible panel-dropout patterns, not to the datasets, and it is a property of the generator rather than of the full observed pattern of not-a-number entries. Because both QDMAC and MMD group rows by this signature, both methods match the distribution of the injected panel-dropout mechanism, not the complete availability pattern of the query batch. All methods within a dataset-split unit received identical splits, panels, masked queries and outcomes.

This intervention evaluates the heterogeneous blockwise test-time dropout. It is not intended to simulate every conventional missing data mechanism. In particular, the mask generator is synthetic, independent of feature values and labels after panel construction, and describes unavailable groups of variables rather than isolated entry-wise missingness.

\subsubsection{2.5 Query-Distribution Mask-Aligned Context}\label{query-distribution-mask-aligned-context}

Let the labeled context be \(C = \{(x_{i},y_{i})\}_{i = 1}^{n}\), and let \(s_{j}\) denote the availability-mask signature of query row \(j\). QDMAC observes only the multiset \(S_{Q} = \{ s_{j}\}_{j = 1}^{m}\). For each signature \(s\), its empirical query frequency is

\({\widehat{p}}_{Q}(s) = \frac{1}{m}\sum_{j = 1}^{m}{\mathbf{1}(}s_{j} = s).\) (1)

For each class stratum \(c\) containing \(n_{c}\) context rows, QDMAC allocates approximately \(n_{c}{\widehat{p}}_{Q}(s)\) rows to every signature. Integer counts are obtained by the largest-remainder apportionment: take the floor of each expected count, then distribute the remaining rows in descending fractional-remainder order with deterministic tie breaking. Thus, counts sum exactly to \(n_{c}\), and every class receives the same target signature distribution up to unavoidable integer rounding. The context rows and allocated signature lists were seed-permuted within each class before assignment.

For a context row assigned signature \(s\), the features belonging to the masked panels in \(s\) are set to missing. Artificial masks are combined with any natural missingness rather than replacing them. The transformed context, unchanged context labels, and originally masked query batch are passed to the TabPFN in an ordinary prediction call. The procedure does not read the query feature values or query labels. Its only query-derived input is the availability mask, which is commonly observable, even when the corresponding measurements are not.

Algorithm 1 states the whole procedure for one dataset-split unit, from panel construction to the single prediction call, so that the interaction between injected and natural missingness is unambiguous.

\emph{Algorithm 1.} QDMAC for one dataset-split unit.

\begin{enumerate}
\def\labelenumi{\arabic{enumi}.}
\item
  \textbf{Split and encode.} Draw a seeded stratified 75/25 context-query split. Fit the categorical code vocabulary on the context split and apply it to both splits; unseen query levels become missing.
\item
  \textbf{Build panels.} On the context split, compute pairwise distances of one minus the absolute Spearman correlation, cluster by average linkage into five groups, and repair singletons so that every panel holds at least two features.
\item
  \textbf{Generate query dropout.} For each query row \(j\), draw \(k_{j} \sim Uniform\{ 1,2,3\}\) and then \(k_{j}\) panels without replacement. Set every feature of those panels to missing. Record the chosen panel set as the signature \(s_{j}\); entries already missing in the source data are left missing but are not recorded in \(s_{j}\).
\item
  \textbf{Count signatures.} Form the empirical distribution \({\widehat{p}}_{Q}(s)\) over the at most 25 distinct signatures observed in this batch, using Equation (1).
\item
  \textbf{Apportion within label strata.} For each class \(c\) with \(n_{c}\) context rows, convert \(n_{c}{\widehat{p}}_{Q}(s)\) to integer counts by largest-remainder apportionment with deterministic tie breaking, so the counts sum exactly to \(n_{c}\). Assign those signatures to the class\textquotesingle s rows under a seeded permutation.
\item
  \textbf{Union with natural missingness.} For each context row, set the features of its assigned panels to missing. Entries already missing stay missing; no imputation or restoration occurs.
\item
  \textbf{Predict.} Pass the transformed context, the unchanged context labels, and the masked query batch to TabPFN in one fit/predict\_proba invocation. Steps 3 to 6 read no query feature value and no query label other than through \(s_{j}\).
\end{enumerate}

Fig. 1 summarizes the QDMAC workflow and contrasts its single-call interface with the native TabPFN and mask-matched deletion.

\includegraphics[width=6.5in,height=4.21622in]{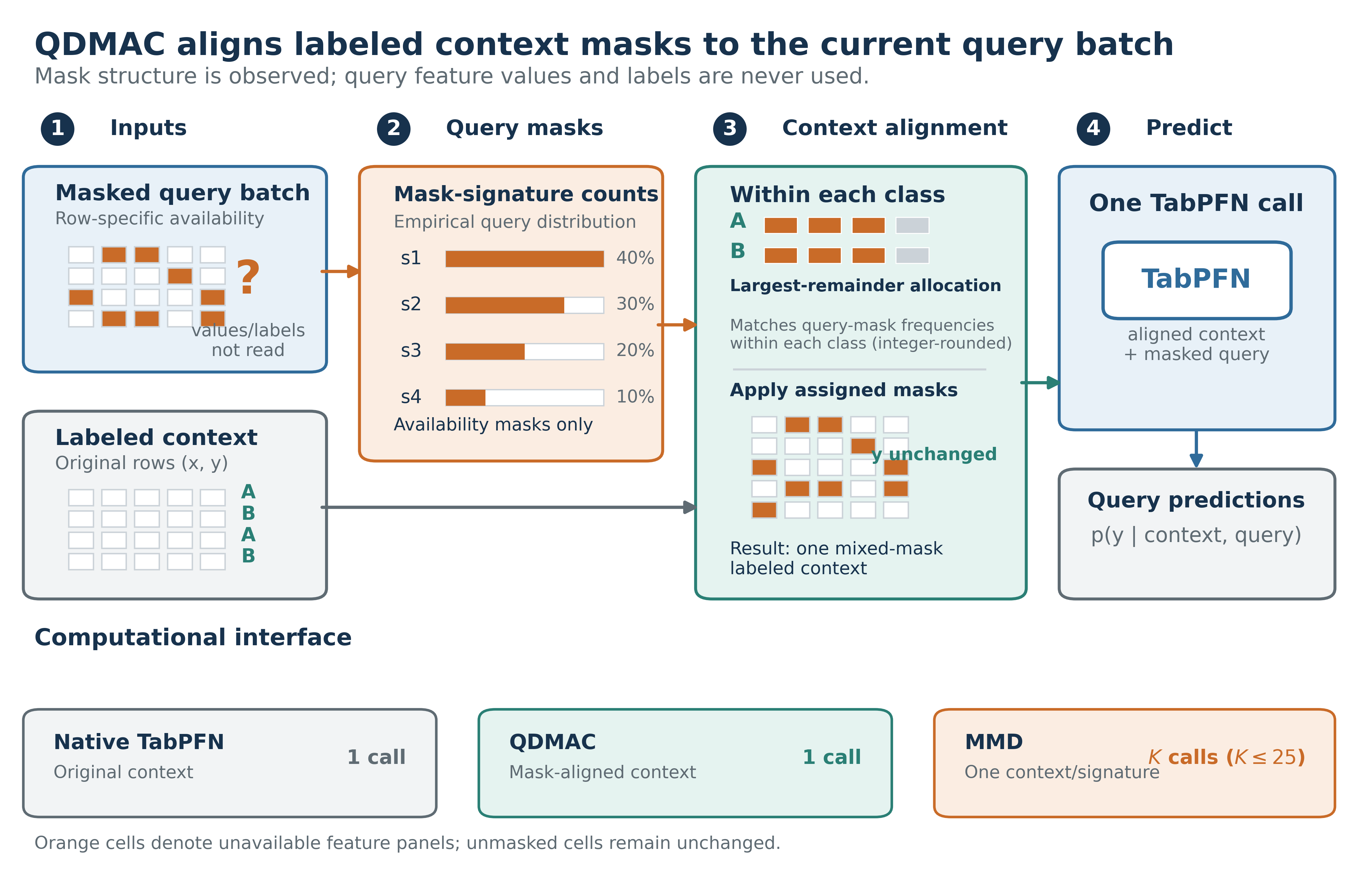}

\textbf{Fig. 1} QDMAC workflow and computational interface

QDMAC is batch-transductive and mask-observable. The context depends on the empirical mask distribution of the current query batch. For a one-row query batch, the distribution is a point mass, and all context rows receive that signature; for a homogeneous multi-row batch, the same reduction occurs. Therefore, the method requires a deployment interface that exposes the current batch\textquotesingle s missingness pattern before prediction.

\subsubsection{2.6 Comparators}\label{comparators}

Native TabPFN receives the fully observed or naturally incomplete labeled context and the artificially masked query batch without context modification. Therefore, it saw the missing entries of each query row but did not receive labeled examples sampled from the batch-level query-mask distribution.

Context-fit median/mode imputation replaced missing numeric query values with context medians and missing categorical query values with context modes before TabPFN prediction. Imputation statistics were calculated from the context only. This comparator represents a simple and inexpensive completion strategy rather than the full range of modern imputation methods.

Mask-matched deletion (MMD) groups query rows by identical signatures. For each group, the corresponding unavailable feature columns were removed from both the context and query data, and TabPFN was called separately. The predictions were reassembled in the original row order. MMD uses the same availability information as QDMAC but can require up to 25 TabPFN calls for one dataset split unit. It was included only in the original study to contextualize the extent of the mask-specific performance gap recovered by the one-call method. We do not call this an oracle.

LightGBM was added as an exploratory conventional reference in the replication study because boosted trees remain strong tabular baselines {[}\hyperref[_Ref2]{2},\hyperref[_Ref8]{8}{]}. Version 4.7.0 used 100 trees, a learning rate of 0.1, 31 leaves, one central processing unit (CPU) thread, and deterministic column-wise training. It was fitted on the unmasked context and predicted the same masked query rows as the TabPFN methods, relying on LightGBM\textquotesingle s native missing-value routing rather than prior imputations. It was not tuned and was not part of the replication decision rule; its results cannot support broad claims against the optimized boosting systems.

Four further arms were computed for every unit of both cohorts after review, when the original outcomes were known (Section 3.8). Random context masking set to missing, in each context row, exactly as many observed entries as QDMAC masks in that row but chose them uniformly at random rather than by panel signature, so the amount of context missingness matched QDMAC while its alignment with the query masks was removed. Independent and identically distributed (i.i.d.) signature assignment gave every context row a signature drawn uniformly at random from the multiset of query signatures, without label strata or apportionment. k-nearest-neighbour (kNN) imputation filled each missing entry from the five nearest context rows that observed the feature, using nan-Euclidean distance on context-standardized features, the neighbour mean for numeric features and the neighbour mode for categorical features. Chained-equations imputation {[}\hyperref[_Ref19]{19}{]} used the scikit-learn IterativeImputer with Bayesian ridge conditional models, ten rounds, and at most 50 nearest features per conditional model, with categorical codes rounded to the observed range. Both imputers were fitted on the context only, and imputed values in columns with at most 30 distinct context values were snapped to the nearest observed context value, because TabPFN can treat such columns as categorical and would otherwise read an off-grid value as an unseen level. Each arm required one TabPFN call per unit.

\subsubsection{2.7 Model and implementation}\label{model-and-implementation}

The experiments used the TabPFN package version 8.1.0 and the V3 default classifier checkpoint tabpfn-v3-classifier-v3\_default.ckpt, with Secure Hash Algorithm 256-bit (SHA-256) digest \nolinkurl{d0d865d54dfbc524f5703104be90620182dca7e5fb2c16de72e9959ea18f3988}, released under the Prior Labs License version 1.2. The architecture and training of this model generation are described in the TabPFN-3 technical report {[}\hyperref[_Ref14]{14}{]}. The classifier was created from the version-specific default constructor without dataset-wise tuning; Table 2 lists the resulting settings so that the experimental model can be read from the manuscript rather than from the package source.

\textbf{Table 2} TabPFN constructor and inference settings

\begin{longtable}[]{@{}
  >{\raggedright\arraybackslash}p{(\columnwidth - 4\tabcolsep) * \real{0.2745}}
  >{\raggedright\arraybackslash}p{(\columnwidth - 4\tabcolsep) * \real{0.3589}}
  >{\raggedright\arraybackslash}p{(\columnwidth - 4\tabcolsep) * \real{0.3667}}@{}}
\toprule\noalign{}
\begin{minipage}[b]{\linewidth}\raggedright
\textbf{Setting}
\end{minipage} & \begin{minipage}[b]{\linewidth}\raggedright
\textbf{Value}
\end{minipage} & \begin{minipage}[b]{\linewidth}\raggedright
\textbf{Note}
\end{minipage} \\
\midrule\noalign{}
\endhead
\bottomrule\noalign{}
\endlastfoot
Checkpoint & tabpfn-v3-classifier-v3\_default.ckpt & V3 default classifier \\
n\_estimators & 8 & Version default \\
auto\_scale\_n\_estimators & True & Never binding here: the per-estimator feature budget is 500 and the largest dataset has 500 features, so the ensemble stayed at 8 members for every unit \\
softmax\_temperature & 0.9 & Version default \\
random\_state & 0 & Package default; split and mask seeds are separate \\
categorical\_features\_indices & Supplied per unit & Indices of all columns typed as categorical after cleaning, reassigned before every fit; set to the surviving indices when MMD deletes columns \\
fit\_mode & fit\_preprocessors & Package default \\
inference\_precision & auto & Package default \\
balance\_probabilities & False & Package default \\
average\_before\_softmax & False & Package default \\
memory\_saving\_mode & auto & Package default \\
n\_preprocessing\_jobs & 1 & Deterministic single-threaded preparation \\
ignore\_pretraining\_limits & False & Package default \\
Device & cuda & Costly silent central processing unit (CPU) fallback is refused \\
Feature or sample subsampling & None requested & No dataset exceeded the per-estimator feature budget \\
\end{longtable}

One classifier object was constructed per study stage and reused across units; only categorical\_features\_indices was reassigned before each fit, and every unit therefore saw the same weights and hyperparameters. Query rows were predicted in a single batch unless a GPU out-of-memory error forced halving, which the stored batching diagnostics record; no unit required a fallback in either cohort. The computation was performed on an NVIDIA GeForce RTX 3080 with 10,240 MB of graphics processing unit (GPU) memory, driver 591.86 and CUDA runtime 13.0, under Python 3.11.2 with PyTorch 2.13.0+cu130, NumPy 2.4.6, pandas 3.0.3, scikit-learn 1.9.0, SciPy 1.17.1 and LightGBM 4.7.0 on Windows. The GPU calls were serialized, whereas the safe preparation tasks were parallelized. The dataset-seed units were atomic and resumable.

Throughout this article, a TabPFN "call" means one fit/predict\_proba invocation of the classifier interface on one context and one query batch. It is not one neural-network forward computation: the default estimator internally aggregates eight preprocessing and inference configurations within that single invocation. The efficiency contrast between QDMAC and MMD is therefore a contrast in interface invocations, and both methods inherit the same internal ensemble.

The implementation includes tests for allocation conservation, label-stratified mask assignment, deterministic seeding, rejection of invalid panel schemas, homogeneous mask reduction, metric orientation, state resumption, and report generation. Source hashes, unit manifests, probability arrays, and metrics were retained for the audit. Native TabPFN, median/mode imputation, and QDMAC each required one TabPFN call per dataset-split unit. The MMD required one call per observed query-mask signature, up to 25 calls per unit. Therefore, the replication omitted MMD and used three TabPFN calls per unit, plus one exploratory LightGBM fit.

\subsubsection{2.8 Outcomes and statistical analysis}\label{outcomes-and-statistical-analysis}

The primary outcome was the multiclass log loss in natural logarithm units. For method \(M\), improvement over native TabPFN was defined as

\(g_{M} = {LL}_{} - {LL}_{},\) (2)

Therefore, a positive value favors the comparator. Accuracy, balanced accuracy {[}\hyperref[_Ref46]{46}{]}, one-versus-rest macro area under the receiver-operating-characteristic curve, and 10-bin top-label expected calibration error were descriptive secondary metrics; multiclass area-under-curve measures require an explicit aggregation convention {[}\hyperref[_Ref47]{47}{]}. Calibration was included because accuracy alone can conceal changes in probabilistic confidence; the reported 10-bin error is one binning-based summary among alternative calibration approaches {[}\hyperref[_Ref48]{48},\hyperref[_Ref49]{49}{]}.

For each dataset and method, the metrics were averaged across five correlated re-splits. Treating datasets as the inferential unit follows standard guidance for comparisons across multiple datasets {[}\hyperref[_Ref50]{50}{]} and avoids treating overlapping re-splits as independent; otherwise, fold-level variance estimates can be misleading {[}\hyperref[_Ref51]{51}{]}. C1 tested the dataset-level QDMAC gains using a two-sided exact Wilcoxon signed-rank test {[}\hyperref[_Ref52]{52}{]} at \(\alpha = 0.05\). The initial claim required a positive median (p \textless{} 0.05). The replication study used the same rule for its independently frozen 15-dataset roster. Exact distributions were enumerated over all sign assignments, and there were no zero gains in either cohort.

C2 defined, for every original-study dataset,

\(D = g_{QDMAC} - 0.5g_{MMD}.\) (3)

The claim required the 95\% dataset-bootstrap interval for the median \(D\) to lie above zero. The interval used 2,000 dataset resamples with seed 0, applying the non-parametric bootstrap principle {[}\hyperref[_Ref53]{53}{]} at the dataset level. Split-bootstrap intervals displayed for individual datasets resample only five correlated re-splits and are descriptive, not inferential confidence intervals, over a population of datasets.

The replication study also reports two explicitly exploratory baseline comparisons: QDMAC versus median/mode imputation and LightGBM versus native TabPFN. After observing the replication outcomes, we calculated the exact sign test and leave-one-dataset-out exact Wilcoxon analyses as sensitivity checks. The nominal-code permutation analysis of Section 3.6, and the C1 tests restricted to coding-invariant datasets that accompany it, were likewise specified and run after the outcomes were known. None of these were part of the frozen-decision rule, and none can add confirmatory weight. The analyses of Section 3.8 were added after review and are likewise post hoc; their exact Wilcoxon tests are reported per cohort, without pooling, for description only.

\subsection{3. Results}\label{results}

\subsubsection{3.1 Initial confirmatory study}\label{initial-confirmatory-study}

QDMAC improved the mean log loss relative to the native TabPFN on seven of the eight datasets. The median dataset-level gain was 0.0491 nats (interquartile range 0.0126--0.1038), and the exact Wilcoxon test supported C1 (\(W_{+} = 34\), \(W_{-} = 2\), two-sided \emph{p} = 0.0234). Gains ranged from \ensuremath{-}0.0010 nats on churn to 0.4150 nats on mfeat-factors (Table 3; Fig. 2). Positive values in Fig. 2 favor QDMAC, and its intervals descriptively resample the five within-dataset re-splits. The near-zero effects on credit-g and churn indicate that the positive cross-dataset result did not imply an important benefit for every dataset.

\includegraphics[width=6.5in,height=4.33333in]{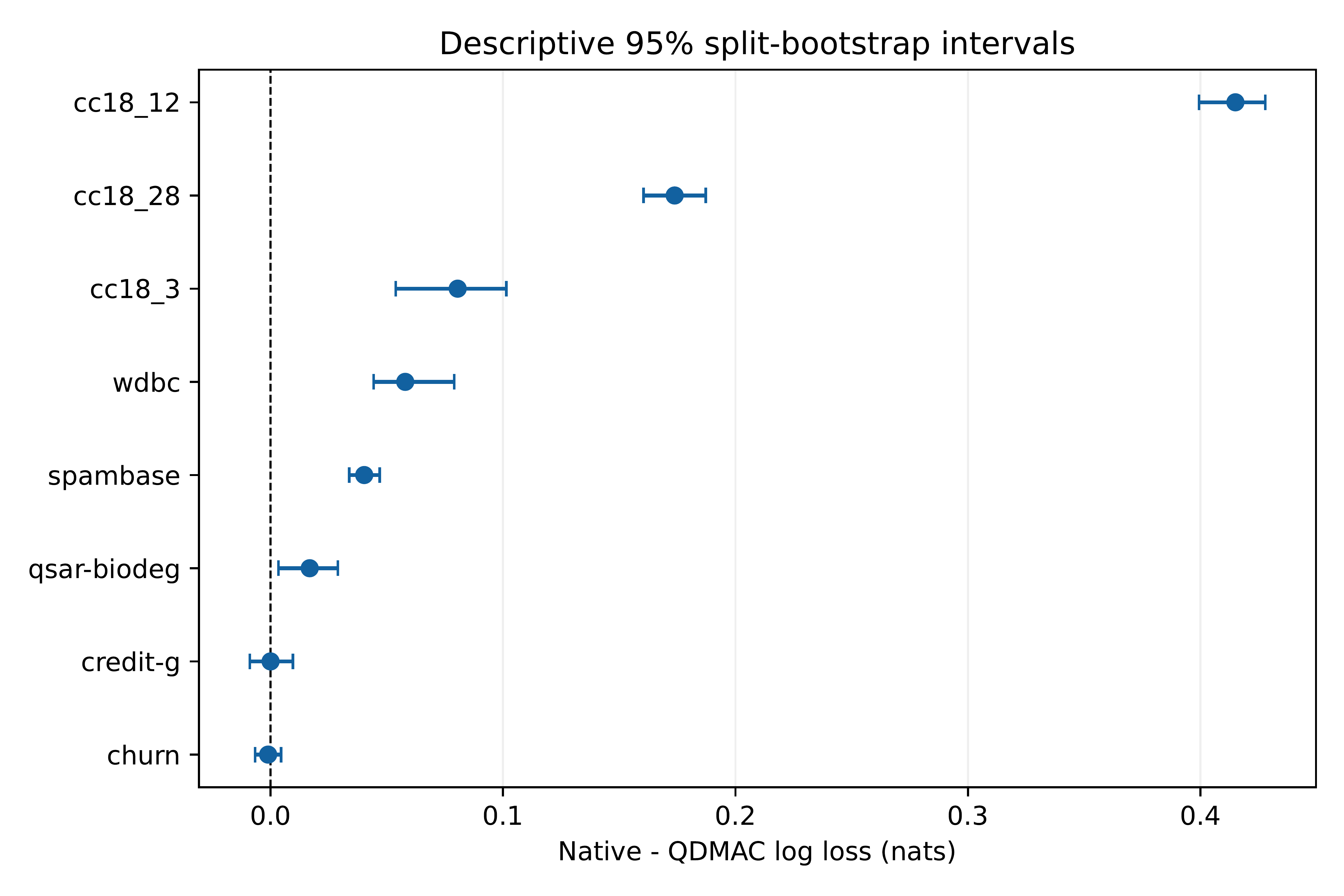}

\textbf{Fig. 2} Initial confirmatory QDMAC gains

Table 3 compares QDMAC and MMD with the native TabPFN. Positive gains favor QDMAC or MMD; the reported QDMAC intervals are descriptive split-bootstrap intervals.

\textbf{Table 3} Initial study dataset-level gains

\begin{longtable}[]{@{}
  >{\raggedright\arraybackslash}p{(\columnwidth - 8\tabcolsep) * \real{0.1699}}
  >{\raggedright\arraybackslash}p{(\columnwidth - 8\tabcolsep) * \real{0.1328}}
  >{\raggedright\arraybackslash}p{(\columnwidth - 8\tabcolsep) * \real{0.2524}}
  >{\raggedright\arraybackslash}p{(\columnwidth - 8\tabcolsep) * \real{0.1157}}
  >{\raggedright\arraybackslash}p{(\columnwidth - 8\tabcolsep) * \real{0.3293}}@{}}
\toprule\noalign{}
\begin{minipage}[b]{\linewidth}\raggedright
\textbf{Dataset}
\end{minipage} & \begin{minipage}[b]{\linewidth}\raggedright
\textbf{QDMAC gain}
\end{minipage} & \begin{minipage}[b]{\linewidth}\raggedright
\textbf{Descriptive 95\% interval}
\end{minipage} & \begin{minipage}[b]{\linewidth}\raggedright
\textbf{MMD gain}
\end{minipage} & \begin{minipage}[b]{\linewidth}\raggedright
\(D = g_{QDMAC} - 0.5g_{MMD}\)
\end{minipage} \\
\midrule\noalign{}
\endhead
\bottomrule\noalign{}
\endlastfoot
credit-g & 0.00003 & {[}\ensuremath{-}0.0089, 0.0096{]} & 0.0203 & \ensuremath{-}0.0101 \\
qsar-biodeg & 0.0169 & {[}0.0034, 0.0290{]} & 0.0507 & \ensuremath{-}0.0085 \\
spambase & 0.0403 & {[}0.0338, 0.0470{]} & 0.0680 & 0.0063 \\
churn & \ensuremath{-}0.0010 & {[}\ensuremath{-}0.0066, 0.0045{]} & 0.0175 & \ensuremath{-}0.0098 \\
wdbc & 0.0580 & {[}0.0444, 0.0791{]} & 0.0918 & 0.0120 \\
kr-vs-kp & 0.0805 & {[}0.0538, 0.1014{]} & 0.0992 & 0.0309 \\
mfeat-factors & 0.4150 & {[}0.3994, 0.4279{]} & 0.6255 & 0.1023 \\
optdigits & 0.1738 & {[}0.1605, 0.1872{]} & 0.1900 & 0.0788 \\
\end{longtable}

The credit-g point estimate is positive but rounds to 0.0000 at four decimal places; five decimal places are shown for that cell to preserve the reported 7-of-8 sign count. Derived \(D\) values were calculated from the unrounded stored gains, so subtracting the displayed rounded components may differ by 0.0001.

The supporting majority-recovery claim, C2, was not supported. Five of eight \(D\) values were positive, but the median was 0.0092 nats and its predeclared 95\% dataset-bootstrap interval crossed zero (\ensuremath{-}0.0091 to 0.0669; Fig. 3). The zero reference in Fig. 3 indicates the pre-declared C2 threshold. Therefore, QDMAC cannot be described as having established recovery of more than half of the native-to-MMD improvement.

\includegraphics[width=6.5in,height=4.33333in]{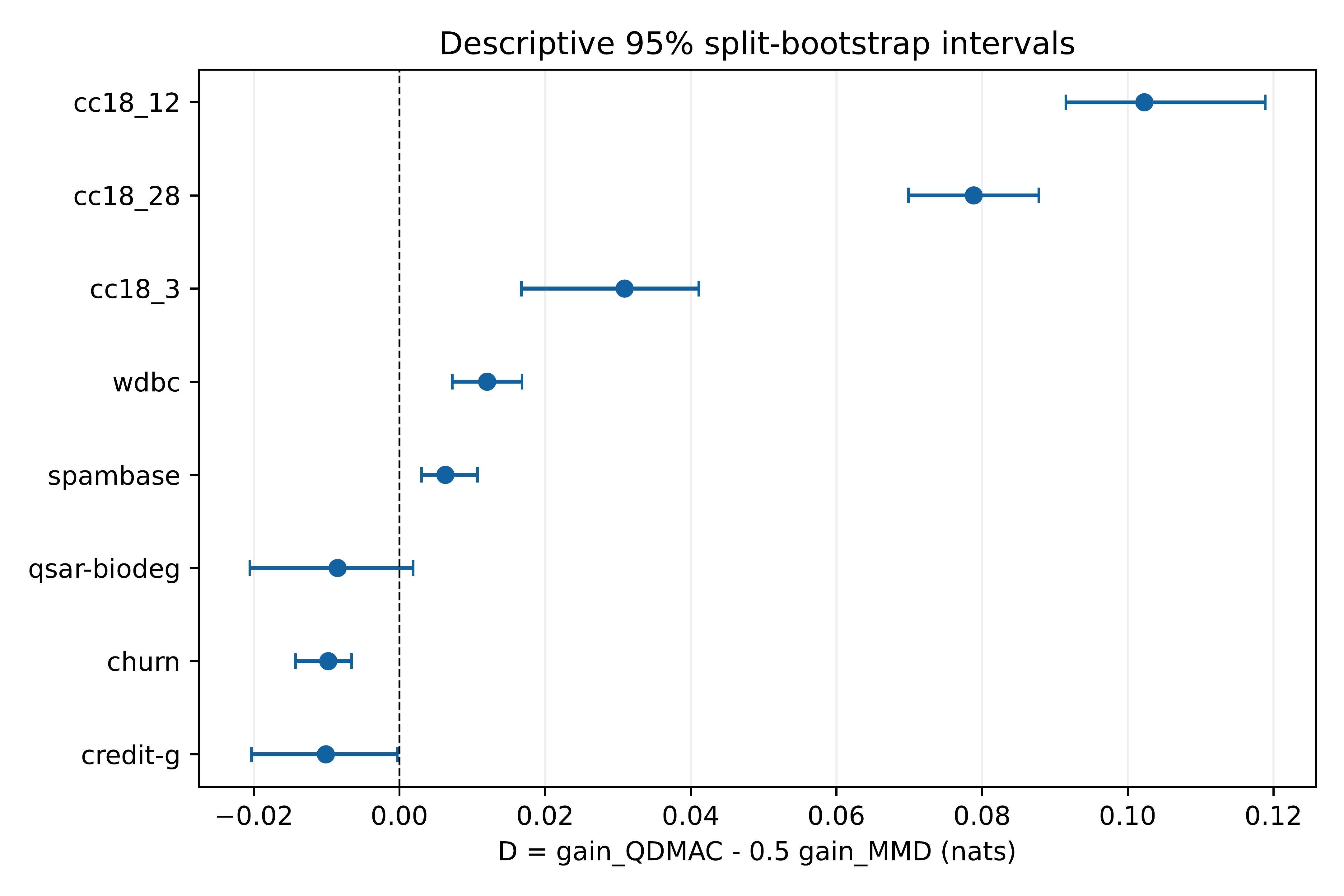}

\textbf{Fig. 3} Initial MMD gap recovery contrast

\subsubsection{3.2 Independent-dataset replication of C1}\label{independent-dataset-replication-of-c1}

The separately frozen replication study reproduced the cross-dataset result. The QDMAC gains were positive in 12 of the 15 datasets, with a median of 0.0308 nats (interquartile range, 0.0004--0.1451). The two-sided exact Wilcoxon test gave \(W_{+} = 104\), \(W_{-} = 16\), and \emph{p} = 0.0103. The effect distribution was heterogeneous: gains ranged from \ensuremath{-}0.0300 nats on madelon to 0.7652 nats on cylinder bands. Nine of the 15 point estimates were smaller than 0.05 nats, while six exceeded 0.10 nats, and none fell between 0.05 and 0.10 nats (Table 4; Fig. 4).

\includegraphics[width=6.5in,height=4.33333in]{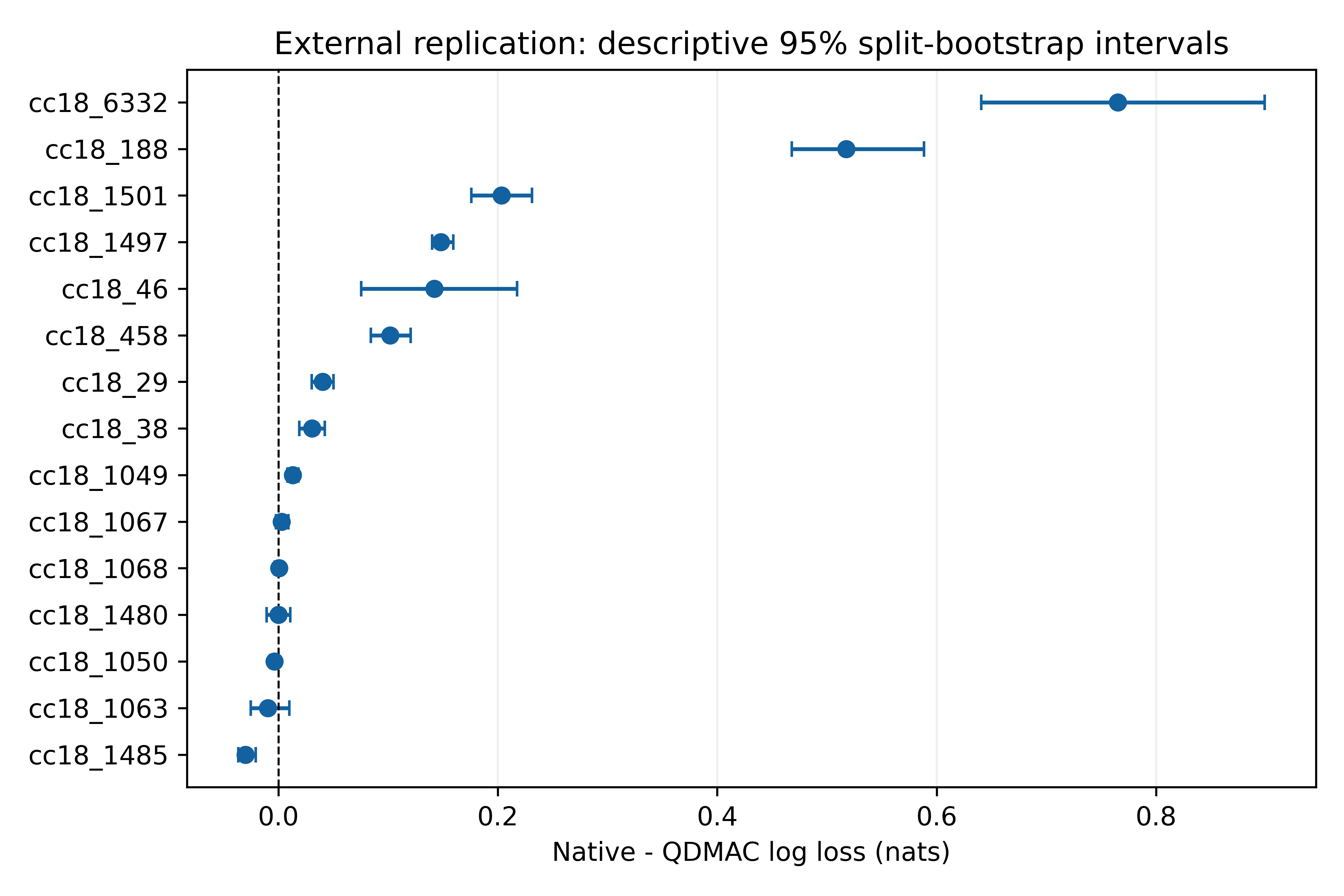}

\textbf{Fig. 4} Replication-cohort QDMAC gains

Table 4 compares QDMAC and median/mode imputation with the native TabPFN. Positive method gains favor the named method over the native TabPFN, and positive QDMAC-minus-imputation values favor QDMAC.

\textbf{Table 4} Replication of dataset-level gains

\begin{longtable}[]{@{}
  >{\raggedright\arraybackslash}p{(\columnwidth - 8\tabcolsep) * \real{0.2500}}
  >{\raggedright\arraybackslash}p{(\columnwidth - 8\tabcolsep) * \real{0.1311}}
  >{\raggedright\arraybackslash}p{(\columnwidth - 8\tabcolsep) * \real{0.2490}}
  >{\raggedright\arraybackslash}p{(\columnwidth - 8\tabcolsep) * \real{0.1732}}
  >{\raggedright\arraybackslash}p{(\columnwidth - 8\tabcolsep) * \real{0.1967}}@{}}
\toprule\noalign{}
\begin{minipage}[b]{\linewidth}\raggedright
\textbf{Dataset}
\end{minipage} & \begin{minipage}[b]{\linewidth}\raggedright
\textbf{QDMAC gain}
\end{minipage} & \begin{minipage}[b]{\linewidth}\raggedright
\textbf{Descriptive 95\% interval}
\end{minipage} & \begin{minipage}[b]{\linewidth}\raggedright
\textbf{Imputation gain}
\end{minipage} & \begin{minipage}[b]{\linewidth}\raggedright
\textbf{QDMAC minus imputation}
\end{minipage} \\
\midrule\noalign{}
\endhead
\bottomrule\noalign{}
\endlastfoot
credit-approval & 0.0404 & {[}0.0305, 0.0504{]} & 0.0136 & 0.0268 \\
sick & 0.0308 & {[}0.0191, 0.0424{]} & \ensuremath{-}0.1484 & 0.1792 \\
splice & 0.1422 & {[}0.0756, 0.2176{]} & \ensuremath{-}1.4715 & 1.6137 \\
eucalyptus & 0.5175 & {[}0.4680, 0.5885{]} & 0.1992 & 0.3183 \\
analcatdata\_authorship & 0.1018 & {[}0.0842, 0.1205{]} & \ensuremath{-}0.4312 & 0.5330 \\
pc4 & 0.0131 & {[}0.0083, 0.0182{]} & \ensuremath{-}0.1518 & 0.1650 \\
pc3 & \ensuremath{-}0.0037 & {[}\ensuremath{-}0.0075, 0.0001{]} & \ensuremath{-}0.0123 & 0.0086 \\
kc2 & \ensuremath{-}0.0095 & {[}\ensuremath{-}0.0252, 0.0099{]} & \ensuremath{-}0.0555 & 0.0460 \\
kc1 & 0.0030 & {[}\ensuremath{-}0.0022, 0.0091{]} & \ensuremath{-}0.0211 & 0.0240 \\
pc1 & 0.0007 & {[}\ensuremath{-}0.0033, 0.0042{]} & \ensuremath{-}0.0162 & 0.0169 \\
ilpd & 0.0001 & {[}\ensuremath{-}0.0106, 0.0109{]} & \ensuremath{-}0.0153 & 0.0155 \\
madelon & \ensuremath{-}0.0300 & {[}\ensuremath{-}0.0367, \ensuremath{-}0.0206{]} & \ensuremath{-}0.0058 & \ensuremath{-}0.0242 \\
wall-robot-navigation & 0.1481 & {[}0.1402, 0.1595{]} & \ensuremath{-}1.0260 & 1.1741 \\
semeion & 0.2035 & {[}0.1758, 0.2312{]} & \ensuremath{-}0.5890 & 0.7924 \\
cylinder-bands & 0.7652 & {[}0.6408, 0.8990{]} & 0.0185 & 0.7467 \\
\end{longtable}

QDMAC-minus-imputation values were calculated from the unrounded stored gains; thus, subtracting the displayed rounded components may differ by 0.0001.

\subsubsection{3.3 Prespecified secondary outcomes}\label{prespecified-secondary-outcomes}

Accuracy, balanced accuracy, macro one-versus-rest AUROC, and 10-bin top-label expected calibration error were computed for every dataset and method in both cohorts and are reported in full in Supplementary Tables S2 and S3. The two cohorts differ in an informative way. In the original cohort QDMAC improved every secondary metric on most datasets: accuracy on seven of eight (median gain 0.0299), balanced accuracy on six of eight (median 0.0352), macro AUROC on seven of eight (median 0.0099), and calibration error on seven of eight (median reduction 0.0256). In the replication cohort the picture is narrower. Top-label accuracy was essentially unchanged, improving on eight of 15 datasets with a median gain of 0.0004, whereas balanced accuracy improved on 13 of 15 (median 0.0188), calibration error fell on 11 of 15 (median reduction 0.0097), and macro AUROC rose on 11 of 15 (median 0.0050).

The replication log-loss gains were therefore associated mainly with better-calibrated and better-ranked probabilities and with minority-class performance, rather than with a change in which class received the top label; several replication datasets are strongly imbalanced, and on those the top label rarely moved. The largest secondary shifts were concentrated in the same datasets that produced the largest log-loss gains, for example cylinder-bands, whose calibration error fell from 0.2632 to 0.0539, and eucalyptus, whose balanced accuracy rose from 0.4582 to 0.5448. These comparisons were prespecified as descriptive secondary outcomes; the sign counts and medians quoted here were computed after the confirmatory outcomes were known and carry no confirmatory weight.

\subsubsection{3.4 Characteristics of the missingness intervention}\label{characteristics-of-the-missingness-intervention}

Supplementary Table S1 reports, for every dataset, the observed severity and structure of the intervention. Because the number of masked panels was drawn uniformly from one to three of five, the expected artificial missingness is 40\% of feature entries, and the observed per-dataset query values fell in a narrow band from 39.3\% to 41.1\%. The fraction of context entries newly set to missing by QDMAC matched the query fraction closely, ranging from 37.6\% to 40.9\%; it falls slightly below the query fraction exactly on the datasets that carry natural missingness, because entries that were already absent cannot be masked again.

Natural missingness was absent or negligible in 19 of the 23 datasets and was material in only four: sick (5.54\% of context entries), cylinder-bands (4.93\%), eucalyptus (3.28\%), and credit-approval (0.63\%). Nearly all query batches exhibited the full set of 25 signatures; only three small batches averaged marginally fewer, kc2 at 24.4 signatures over 131 query rows, cylinder-bands at 24.6 over 135, and ilpd at 24.8 over 146. Panel sizes were highly unequal on wide datasets, because average-linkage clustering after singleton repair concentrates weakly correlated features into one large panel; mfeat-factors ranged from 2 to 142 features per panel and semeion from 11 to 96, whereas ilpd, with only ten features, produced five balanced panels of two. Panel cohesion, measured as mean within-panel minus mean cross-panel absolute Spearman correlation, likewise varied widely, from 0.003 on madelon to 0.391 on wdbc. Every dataset and seed satisfied the non-degeneracy screen. These quantities are reported so that the moderators discussed in Section 4 can be inspected; they were not used to select datasets or to form any claim.

\subsubsection{3.5 Exploratory baselines and post-hoc sensitivity}\label{exploratory-baselines-and-post-hoc-sensitivity}

In the replication cohort, QDMAC had a lower log loss than context-fit median/mode imputation on 14 of the 15 datasets. The median QDMAC advantage was 0.1650 nats, and an exploratory exact Wilcoxon comparison yielded \emph{p} = 0.00061. The large imputation losses on splice (\ensuremath{-}1.4715 nats relative to native TabPFN) and wall-robot-navigation (\ensuremath{-}1.0260 nats) were reproduced from the saved probability arrays during the independent audit rather than arising from reporting errors. A plausible, untested explanation is that replacing all missing panels with common context values removes informative availability patterns and can produce overconfident predictions; however, the present experiment was not designed to establish that mechanism. This comparison indicates that simple completion was not an adequate substitute for mask alignment in these experiments. It does not establish superiority over learned, multiple, or foundation model imputation methods. Section 3.8 extends the comparison to kNN and chained-equations imputation.

The configured LightGBM reference had a lower log loss than the native TabPFN on 0 of 15 replication datasets; its median gain relative to the native TabPFN was \ensuremath{-}0.2757 nats. Because this was one fixed, untuned configuration, the result is descriptive and should not be generalized to tuned LightGBM or gradient boosting.

Post-hoc sensitivity analyses reduced the concern that the replication test was driven solely by a few large effects. The exact two-sided sign test for 12 of the 15 positive datasets yielded \emph{p} = 0.0352. All 15 leave-one-dataset-out exact Wilcoxon tests remained below 0.05, with \emph{p} values ranging from 0.00403 to 0.0203, including the analysis omitting the largest gain. These checks were conducted after the outcome inspection and were not additional confirmatory tests.

\subsubsection{3.6 Sensitivity of panel construction to nominal coding}\label{sensitivity-of-panel-construction-to-nominal-coding}

Because panels define the intervention, we tested post hoc how far the frozen partitions depend on the arbitrary code order given to multi-level nominal features. For every dataset and every frozen seed we redrew the same context split, randomly relabeled the integer codes of each nominal column with three or more observed levels, and reran panel construction unchanged, 20 times per seed, giving 100 permuted partitions per exposed dataset. Agreement with the frozen partition was measured by the Adjusted Rand Index (ARI). Supplementary Table S4 reports the result.

Fifteen of the 23 datasets carry no nominal feature with three or more levels and are therefore provably unaffected: absolute Spearman correlation is invariant to relabeling a binary or constant column, so their partitions are identical under any coding. The remaining eight datasets are exposed, and on those the partitions are not stable. Mean ARI ranged from 0.151 on splice, whose 60 features are all four-to-six-level nominals, to 0.866 on sick, which has a single multi-level nominal among 29 features; credit-g reached 0.363, credit-approval 0.407, eucalyptus 0.465, churn 0.578, kr-vs-kp 0.688, and cylinder-bands 0.785. The permuted partitions remained legitimate rather than degenerate: all 800 permuted replicates satisfied the within-panel versus cross-panel screen. What changes is not the validity of the panels but their identity, and with it the specific blockwise intervention applied.

We therefore repeated the C1 test on the subset of each cohort that is invariant to nominal coding. In the original cohort all five invariant datasets showed positive gains (qsar-biodeg, spambase, wdbc, mfeat-factors, optdigits; median 0.0580), but with \(n = 5\) the two-sided exact Wilcoxon test cannot fall below 0.05 and returned \emph{p} = 0.0625. In the replication cohort the ten invariant datasets gave seven positive gains, a median of 0.0018, and \emph{p} = 0.2754; the five exposed datasets were all positive with a median of 0.1422 and \emph{p} = 0.0625. The replication result is thus not robust to removing the datasets whose panels depend on nominal code order, and those datasets contributed the two largest gains in that cohort as well as the fifth largest. This is a stronger perturbation than the leave-one-dataset-out checks of Section 3.5, which drop one dataset at a time and all remained below 0.05.

Two readings are consistent with these numbers, and the present design cannot separate them. Datasets rich in multi-level nominal structure may genuinely have stronger panel structure and hence more to gain from mask alignment, in which case their exclusion removes signal rather than artifact. Alternatively, the specific partitions drawn for those datasets may have been unusually favorable. We report the analysis in full rather than resolve it, and Section 4.1 treats it as a limitation on the strength of the replication claim rather than as a refutation of C1.

\subsubsection{3.7 Computational audit}\label{computational-audit}

The original report revalidated all 40 of 40 dataset-seed unit manifests and 160 saved probability arrays: one array per unit for each of the native TabPFN, median/mode imputation, MMD, and QDMAC. Its 800 metric cells represent five metrics for each of the four methods across 40 units. The original-cohort median/mode results are retained in the archived per-method tables but were not part of the original C1 or C2 inferential comparisons. All panel checks passed, and every unit used the frozen source-hash set. The replication audit revalidated 75 of 75 unit manifests and 300 probability arrays: native TabPFN, median/mode imputation, QDMAC, and LightGBM for each unit. Its 1,500 metric cells likewise represent five metrics for four methods across 75 units, and all 75 panel invariants passed. Prediction probabilities, class order, simplex constraints, metric recomputation, method inputs, source hashes, and frozen roster metadata were checked using the saved artifacts. The code test suite contained 71 passing tests at the end of the experimental work.

\subsubsection{3.8 Post-hoc analyses added in revision}\label{post-hoc-analyses-added-in-revision}

Four further analyses were run after review on both cohorts, with the frozen splits, panels, query dropout, model, and settings. Native TabPFN and QDMAC were recomputed for all 115 dataset-split units and matched the stored log losses exactly. Table 5 summarizes the dataset-level results, and Supplementary Tables S5 and S6 give the per-dataset values. These analyses are exploratory and carry no confirmatory weight.

\textbf{Table 5} Post-hoc analyses added in revision. Differences are dataset-level mean log-loss reductions in nats; positive values favor the first-named method; \emph{p} is the two-sided exact Wilcoxon signed-rank test within each cohort

\begin{longtable}[]{@{}
  >{\raggedright\arraybackslash}p{(\columnwidth - 12\tabcolsep) * \real{0.2704}}
  >{\raggedright\arraybackslash}p{(\columnwidth - 12\tabcolsep) * \real{0.1282}}
  >{\raggedright\arraybackslash}p{(\columnwidth - 12\tabcolsep) * \real{0.1169}}
  >{\raggedright\arraybackslash}p{(\columnwidth - 12\tabcolsep) * \real{0.0974}}
  >{\raggedright\arraybackslash}p{(\columnwidth - 12\tabcolsep) * \real{0.1327}}
  >{\raggedright\arraybackslash}p{(\columnwidth - 12\tabcolsep) * \real{0.1327}}
  >{\raggedright\arraybackslash}p{(\columnwidth - 12\tabcolsep) * \real{0.1217}}@{}}
\toprule\noalign{}
\begin{minipage}[b]{\linewidth}\raggedright
\textbf{Comparison}
\end{minipage} & \begin{minipage}[b]{\linewidth}\raggedright
\textbf{Original positive}
\end{minipage} & \begin{minipage}[b]{\linewidth}\raggedright
\textbf{Original median}
\end{minipage} & \begin{minipage}[b]{\linewidth}\raggedright
\textbf{Original p}
\end{minipage} & \begin{minipage}[b]{\linewidth}\raggedright
{\small\bfseries Replication positive}
\end{minipage} & \begin{minipage}[b]{\linewidth}\raggedright
{\small\bfseries Replication median}
\end{minipage} & \begin{minipage}[b]{\linewidth}\raggedright
{\small\bfseries Replication p}
\end{minipage} \\
\midrule\noalign{}
\endhead
\bottomrule\noalign{}
\endlastfoot
QDMAC vs. native (frozen panels) & 7/8 & 0.0491 & 0.0234 & 12/15 & 0.0308 & 0.0103 \\
Random context masking vs. native & 7/8 & 0.0291 & 0.0391 & 11/15 & 0.0286 & 0.0181 \\
QDMAC vs. random context masking & 7/8 & 0.0129 & 0.0156 & 11/15 & 0.0032 & 0.0479 \\
I.i.d. assignment vs. native & 7/8 & 0.0448 & 0.0156 & 11/15 & 0.0320 & 0.0067 \\
QDMAC vs. i.i.d. assignment & 5/8 & 0.0015 & 0.3828 & 7/15 & \ensuremath{-}0.0001 & 0.5995 \\
kNN imputation vs. native & 1/8 & \ensuremath{-}0.1529 & 0.1094 & 6/15 & \ensuremath{-}0.0144 & 0.3591 \\
QDMAC vs. kNN imputation & 8/8 & 0.1726 & 0.0078 & 11/15 & 0.0985 & 0.0067 \\
Chained-equations imputation vs. native & 0/8 & \ensuremath{-}0.1696 & 0.0078 & 1/15 & \ensuremath{-}0.0402 & 0.0043 \\
QDMAC vs. chained-equations imputation & 8/8 & 0.1892 & 0.0078 & 14/15 & 0.0986 & 0.00043 \\
QDMAC vs. native, 3 Spearman panels & 6/8 & 0.0190 & 0.1484 & 12/15 & 0.0148 & 0.0125 \\
QDMAC vs. native, 7 Spearman panels & 7/8 & 0.0397 & 0.0156 & 10/14 & 0.0553 & 0.0107 \\
QDMAC vs. native, random 5-panel partition & 7/8 & 0.0303 & 0.0234 & 10/15 & 0.0212 & 0.0353 \\
\end{longtable}

Random context masking reduced log loss relative to native TabPFN on 7 of 8 original and 11 of 15 replication datasets, with medians of 0.0291 and 0.0286 nats. Introducing missing values into the labeled context therefore accounts for a substantial part of the QDMAC gain. QDMAC was nevertheless better than random masking on 7 of 8 original datasets (median 0.0129 nats, \emph{p} = 0.0156) and on 11 of 15 replication datasets (median 0.0032 nats, \emph{p} = 0.0479). Aligning the context masks with the query panel signatures thus added a consistent increment over unaligned masking at the same rate, although in the replication cohort that increment was small.

Replacing the deterministic, label-stratified largest-remainder assignment by i.i.d. random sampling of query signatures gave nearly the same gains (medians 0.0448 and 0.0320 nats relative to native TabPFN) and did not differ from QDMAC (\emph{p} = 0.3828 and 0.5995). With hundreds of context rows and at most 25 signatures, random sampling already approximates the query distribution closely, so the deterministic rule mainly provides exact reproducibility and class balance. Both variants require the same single TabPFN call.

Both additional imputers usually increased the TabPFN log loss relative to leaving the masked entries missing: kNN imputation did so on 7 of 8 and 9 of 15 datasets, and chained-equations imputation on 8 of 8 and 14 of 15. QDMAC had a lower log loss than kNN imputation on 8 of 8 and 11 of 15 datasets and than chained-equations imputation on 8 of 8 and 14 of 15, with medians between 0.0985 and 0.1892 nats. These results agree with the median/mode comparison of Section 3.5, but they still do not cover learned imputers.

For the panel-construction analysis the frozen intervention was rebuilt in three alternative ways: average-linkage Spearman clustering into three panels, the same clustering into seven panels, and a random equal-size partition into five panels that ignores correlation and is therefore invariant to nominal coding. For \(K\) panels, the number of masked panels per query row was drawn uniformly from \(\left\{ 1,\ldots,K - 2 \right\}\), which reproduces the frozen \(\left\{ 1,2,3 \right\}\) for \(K = 5\); three panels thus gave one masked panel and three signatures per batch, and seven panels gave one to five masked panels and 68 to 119 observed signatures. The seven-panel variant was not possible for ilpd, which has only ten features. Each variant was compared with native TabPFN under its own dropout. QDMAC reduced log loss under every variant: with three panels on 6 of 8 and 12 of 15 datasets (medians 0.0190 and 0.0148 nats; \emph{p} = 0.1484 and 0.0125), with seven panels on 7 of 8 and 10 of 14 (0.0397 and 0.0553; \emph{p} = 0.0156 and 0.0107), and with the random partition on 7 of 8 and 10 of 15 (0.0303 and 0.0212; \emph{p} = 0.0234 and 0.0353). The direction of the effect therefore did not depend on the specific correlation-based partition or on the choice of five panels. Gains were smallest with three panels, where each query row lost a single panel and the batch contained only three signatures, and the random partition shows that panels need not be correlated feature groups for alignment to help.

\subsection{4. Discussion}\label{discussion}

Across an initial frozen study and a separately frozen independent-dataset replication, aligning the labeled context mask distribution with the current query batch improved the TabPFN log loss under heterogeneous panel dropout. The median gains were modest, 0.0491 and 0.0308 nats, but their direction was consistent across seven of eight and 12 of 15 datasets. Replication is important because the original roster was small and partly fixed during the study design; the replication roster was selected by an outcome-blind deterministic rule and evaluated only after its protocol was frozen.

QDMAC changes the information presented to an in-context learner rather than estimating absent feature values. The native TabPFN already encodes missing entries and is trained with missingness variation {[}\hyperref[_Ref13]{13}{]}. QDMAC asks a different question: which labeled examples, in terms of availability structure, should define the prompt for the current deployment batch? It retains every context row but masks it according to the frequencies of the query signatures. Label-stratified allocation prevents the mask identity from becoming an avoidable proxy for the class, whereas a single mixed-mask context preserves the one-call interface.

This interpretation distinguishes QDMAC from other imputation methods. Classical and learned imputers seek plausible completions {[}\hyperref[_Ref21]{21},\hyperref[_Ref25]{25}{]}, and TabImpute extends zero-shot foundation model methods to achieve this goal {[}\hyperref[_Ref33]{33}{]}. NeuMiss builds missingness into a fitted predictive architecture {[}\hyperref[_Ref29]{29}{]}. QDMAC neither completes the missing cells nor trains a new predictor. It deliberately removes the observed context entries so that the distribution of the labeled observation patterns approximates that of the query batch. Therefore, it is most naturally viewed as mask-conditioned prompt construction. The random-masking control of Section 3.8 qualifies this view: part of the gain arises from presenting incomplete labeled rows at all, and alignment with the query masks adds a smaller increment on top of it.

DAGAN provides the closest conceptual precedent for adapting training data to a target missingness process {[}\hyperref[_Ref35]{35}{]}. The present contribution is narrower but operationally simpler: no generator is learned, no feature value is synthesized, and no downstream model is retrained in the proposed method. Its empirical mask-matching step is specifically designed for fixed in-context learners. Therefore, QDMAC should not be considered the first missingness-distribution adaptation method.

The failure of C2 was an important negative result. Mask-matched deletion resulted in larger gains on most original datasets, and the data did not establish that QDMAC recovered more than half of that improvement. A one-call method trades mask-specific context consistency for the efficiency of model invocation: MMD forms a separate feature space and TabPFN call for each signature, whereas QDMAC combines signatures in one prompt. We did not measure wall-clock, energy, or deployment costs under a controlled timing protocol; therefore, this call-count distinction is architectural rather than an empirical speed claim.

The exploratory imputation comparison was favorable to QDMAC for median/mode, kNN, and chained-equations imputation alike. All three imputers usually increased the TabPFN log loss relative to leaving the masked entries missing, which suggests that, for a model that natively encodes missingness, replacing an unavailable panel by point estimates discards the information that the panel was unavailable. Learned imputers were still not tested. Modern imputation performance varies substantially by dataset and missingness pattern, as illustrated by the work on learned, pattern-aware, and zero-shot methods {[}\hyperref[_Ref25]{25},\hyperref[_Ref32]{32},\hyperref[_Ref33]{33}{]}. A stronger future benchmark should compare QDMAC with missForest, GAIN-type methods, CACTI, TabImpute, and combinations in which the imputed query is paired with either the native or mask-aligned context. Such a factorial design could separate the benefits of completing values from those of aligning the observation patterns.

The results also caution against overemphasizing the significance of aggregates. Several gains in both cohorts were near zero, and QDMAC harmed madelon by approximately 0.030 nats. Conversely, a few multiclass or difficult datasets produced large improvements. The leave-one-out analysis supports the directional robustness of the replication statistic but does not explain this heterogeneity. Candidate moderators include the number and balance of mask signatures, panel cohesion, feature redundancy, class count, natural missingness, and native TabPFN confidence. Supplementary Table S1 now reports these quantities so that the conjecture can be inspected rather than merely asserted, and two patterns are visible by eye. The largest gains tended to arise where native TabPFN was poorly calibrated to begin with: the two replication datasets with the highest native top-label calibration error, cylinder-bands at 0.2632 and eucalyptus at 0.2380, produced the two largest replication gains. Conversely madelon, the dataset with essentially no panel cohesion, was the one clearly harmed. With 23 datasets and no prespecified moderator model, these observations are hypotheses. Any such analysis would be exploratory unless prospectively specified in new data.

A further caution concerns how the intervention itself was defined. Panels were inferred from correlation structure, and for datasets containing multi-level nominal features that inference depends on an arbitrary coding choice. The post-hoc permutation analysis in Section 3.6 shows the dependence is not negligible, and that the replication test loses significance when the affected datasets are removed. This does not overturn the confirmatory result, whose five coding-invariant datasets all improved, but it does mean the size of the replication effect should not be read as settled. The natural next experiment is to rebuild panels from a mixed-type association measure and rerun both cohorts unchanged in every other respect, which would test whether the effect survives a coding-free definition of the intervention. The random-partition analysis of Section 3.8 gives a partial answer: a partition that ignores both correlation and nominal coding still produced gains in both cohorts (\emph{p} = 0.0234 and 0.0353), although it also changes the intervention itself.

\subsubsection{4.1 Limitations}\label{limitations}

First, the panels are not uniquely identified by the data for every dataset. Absolute Spearman correlation applied to integer-coded nominal features depends on an arbitrary code order whenever a feature has three or more levels, and Section 3.6 shows that the resulting partitions are unstable on the eight datasets that carry such features. Restricting C1 to the coding-invariant datasets leaves the direction of every original-cohort gain intact but leaves the replication test without statistical support. A mixed-type association measure, or panels supplied by domain knowledge rather than inferred from correlation, would remove this dependence; doing so requires regenerating the intervention and rerunning both cohorts, which we did not do. Section 3.8 shows that the direction of the effect held with three and seven correlation panels and with a random partition, but this does not replace a mixed-type rebuild of the frozen intervention. Readers should treat the replication \emph{p} value as conditional on one draw from a family of defensible panel partitions.

Second, the missingness intervention was synthetic. It models the heterogeneous loss of correlated feature panels but not value-dependent missingness, changing measurement policies over time, query-selection effects, or errors in the mask metadata. The panels were learned from the correlation structure and were not validated as real acquisition bundles. Therefore, the results should be described as robust under test-time panel dropout, not structural missingness in general.

Third, QDMAC is batch-transductive and requires observable query availability masks. Its context can change with the batch composition, and very small batches provide a noisy empirical distribution. We did not test streaming updates, delayed batching, mask distribution drift, or privacy constraints on sharing availability patterns. Although no query values or labels are used, the mask patterns can be sensitive in some applications.

Fourth, the evidence concerns TabPFN V3 with one pinned default checkpoint and a package version. The method may interact differently with other TabPFN versions, ensembles, preprocessing configurations, regression models, or other in-context tabular foundation models. The two cohorts contain only OpenML classification datasets within bounded size and class count ranges. Some domains were repeated, including digit recognition in the original cohort and software defect datasets in the replication cohort; therefore, 23 datasets did not represent 23 independent application domains.

Fifth, the baseline coverage was limited. MMD was too call-intensive to repeat in the replication study, and its C2 claim was already unsupported. The imputation baselines were median/mode and, post hoc, kNN and chained-equations imputation; learned imputers such as missForest, GAIN, or TabImpute were not tested, whereas LightGBM was fixed and untuned. Therefore, we do not claim universal superiority over missing-data methods or conventional learners.

Sixth, the original roster contained only eight datasets and was not obtained through a single systematic sampling rule. The replication roster used a deterministic structural policy, but that policy selected the first 15 passing OpenML-CC18 IDs rather than a random sample. Dataset-level exact tests quantify the consistency within these rosters; however, they do not convert the datasets into a probability sample of all tabular problems. A different sampling method would mainly change what the cohort-level estimate represents. A simple random sample of eligible OpenML-CC18 datasets, or a sample stratified by domain, size, or feature type, would let the median gain be read as an estimate for a defined population of tasks and would avoid the clustering that ascending-ID order produced here, where five of the 15 replication datasets are software-defect datasets. It would not change the effect of QDMAC on any individual dataset, which depends only on that dataset\textquotesingle s panels and masks, and it would not change the computational cost per admitted dataset, which remains three TabPFN calls per unit; random sampling would, however, need a larger roster or repeated draws to separate sampling variability from the method effect. The deterministic rule was chosen because it is fully reproducible and leaves no room for an outcome-dependent draw. Within each unit, QDMAC also assigns signatures to context rows by deterministic apportionment rather than by random sampling; Section 3.8 compares the two.

Finally, the study demonstrated prediction changes but not the mechanism. We did not interrogate internal representations. The post-hoc random-masking control indicates that masking context entries at the QDMAC rate accounts for part of the gain and query-aligned panel masks for a further, smaller part, but it does not identify the mechanism. Replacing label-stratified largest-remainder apportionment by i.i.d. assignment did not change the results, and the union with natural context missingness was not ablated. A development-only identity-permutation control did not meet its prespecified bar and was dropped before the confirmation. Mechanistic and component-level claims require dedicated interventions and validation data.

\subsection{5. Conclusions}\label{conclusions}

QDMAC is a deterministic, training-free method for adapting TabPFN\textquotesingle s labeled context to the availability-mask distribution of an unlabeled query batch. Under frozen heterogeneous panel-dropout experiments, it improved probabilistic classification across an eight-dataset initial cohort and was replicated on 15 additional datasets, while using one ordinary TabPFN call and no query values or labels. The supporting claim relative to multi-call mask-matched deletion was not supported, several dataset effects were negligible or negative, and the replication test proved sensitive to how correlated feature panels were derived for datasets containing multi-level nominal features. Therefore, the appropriate conclusion is specific: the mask-aligned context can improve the TabPFN log loss under the tested batch-observable panel-dropout regime. Broader claims require real acquisition missingness, stronger imputation and tuned learner baselines, other foundation models, and prospectively designed moderator analyses.

\subsection{Supplementary Materials}\label{supplementary-materials}

The following are available in the \href{https://doi.org/10.5281/zenodo.23752085}{\ul{Zenodo archive}}: Table S1, missingness intervention and panel characteristics for all 23 datasets; Table S2 and Table S3, the prespecified secondary metrics for every dataset and method in the original and replication cohorts; Table S4, the nominal-code permutation sensitivity of panel construction; Tables S5 and S6, per-dataset log-loss gains of the post-hoc analyses of Section 3.8. The archive also contains the frozen protocols, complete per-dataset and per-method tables, machine-readable statistics, generated figures, probability-array audits, source hashes, environment manifests, and the test suite. Raw unit artifacts are resumable and hash-bound.

\subsection{Statements and Declarations}\label{statements-and-declarations}

\textbf{Funding}

This study received no external funding.

\textbf{Competing Interests}

The authors declare no competing interests. The affiliations listed in this manuscript are provided solely to identify the authors. The authors\textquotesingle{} affiliated institutions and employers did not sponsor, fund, direct, or influence this research and had no role in this study. The views expressed are solely those of the authors and do not necessarily represent those of their affiliated institutions or employers.

\textbf{Ethics Approval}

Not applicable. This study analyzed only publicly available, previously published datasets and involved no human participants or animals.

\textbf{Data Availability}

All datasets are publicly available through OpenML using the dataset identifiers and versions listed in Table 1. The roster manifests, analysis outputs, and audit artifacts are available in the \href{https://doi.org/10.5281/zenodo.23752085}{\ul{Zenodo archive}}. The pinned TabPFN checkpoint is identified by the filename and SHA-256 hash in Section 2.7; access remains subject to the model provider\textquotesingle s terms.

\textbf{Code Availability}

The source code, frozen protocols, environment manifest, and test suite are available in the same \href{https://doi.org/10.5281/zenodo.23752085}{\ul{Zenodo archive}}.

\textbf{Author Contributions}

Conceptualization: P.P. and A.M.; methodology: S.V.A., U.S.G.I., R.K.S., and A.M.; software: A.M.; validation: S.V.A., U.S.G.I., and R.K.S.; formal analysis: A.M. and P.P.; investigation: S.V.A., U.S.G.I., and A.M.; data curation: A.M.; writing---original draft preparation: P.P. and A.M.; writing---review and editing: S.V.A., U.S.G.I., R.K.S., and P.P.; visualization: A.M.; supervision: P.P.; project administration: P.P. All authors have read and agreed to the submitted version of the manuscript.

\subsection{References}\label{references}

\phantomsection\label{_Ref1}{}{[}\hyperref[_Ref1]{1}{]} Chen, T.; Guestrin, C. XGBoost: A scalable tree boosting system. \emph{Proceedings of the 22nd ACM SIGKDD International Conference on Knowledge Discovery and Data Mining}, 785--794. 2016. \url{https://doi.org/10.1145/2939672.2939785}

\phantomsection\label{_Ref2}{}{[}\hyperref[_Ref2]{2}{]} Ke, G.; Meng, Q.; Finley, T.; Wang, T.; Chen, W.; Ma, W.; Ye, Q.; Liu, T.-Y. LightGBM: A highly efficient gradient boosting decision tree. \emph{Advances in Neural Information Processing Systems} \textbf{2017}, \emph{30}, 3146--3154. \url{https://proceedings.neurips.cc/paper_files/paper/2017/hash/6449f44a102fde848669bdd9eb6b76fa-Abstract.html}

\phantomsection\label{_Ref3}{}{[}\hyperref[_Ref3]{3}{]} Prokhorenkova, L.; Gusev, G.; Vorobev, A.; Dorogush, A.V.; Gulin, A. CatBoost: Unbiased boosting with categorical features. \emph{Advances in Neural Information Processing Systems} \textbf{2018}, \emph{31}, 6638--6648. \url{https://proceedings.neurips.cc/paper/2018/hash/14491b756b3a51daac41c24863285549-Abstract.html}

\phantomsection\label{_Ref4}{}{[}\hyperref[_Ref4]{4}{]} Arik, S.Ö.; Pfister, T. TabNet: Attentive interpretable tabular learning. \emph{Proceedings of the AAAI Conference on Artificial Intelligence} \textbf{2021}, \emph{35}(8), 6679--6687. \url{https://doi.org/10.1609/aaai.v35i8.16826}

\phantomsection\label{_Ref5}{}{[}\hyperref[_Ref5]{5}{]} Gorishniy, Y.; Rubachev, I.; Khrulkov, V.; Babenko, A. Revisiting deep learning models for tabular data. \emph{Advances in Neural Information Processing Systems} \textbf{2021}, \emph{34}, 18932--18943. \url{https://proceedings.neurips.cc/paper/2021/hash/9d86d83f925f2149e9edb0ac3b49229c-Abstract.html}

\phantomsection\label{_Ref6}{}{[}\hyperref[_Ref6]{6}{]} Gorishniy, Y.; Rubachev, I.; Kartashev, N.; Shlenskii, D.; Kotelnikov, A.; Babenko, A. TabR: Tabular deep learning meets nearest neighbors. \emph{International Conference on Learning Representations}, 18209--18249. 2024. \url{https://proceedings.iclr.cc/paper_files/paper/2024/hash/4ef594af0d9a519db8fb292452c461fa-Abstract-Conference.html}

\phantomsection\label{_Ref7}{}{[}\hyperref[_Ref7]{7}{]} Shwartz-Ziv, R.; Armon, A. Tabular data: Deep learning is not all you need. \emph{Information Fusion} \textbf{2022}, \emph{81}, 84--90. \url{https://doi.org/10.1016/j.inffus.2021.11.011}

\phantomsection\label{_Ref8}{}{[}\hyperref[_Ref8]{8}{]} Grinsztajn, L.; Oyallon, E.; Varoquaux, G. Why do tree-based models still outperform deep learning on typical tabular data? \emph{Advances in Neural Information Processing Systems} \textbf{2022}, \emph{35}, 507--520. \url{https://proceedings.neurips.cc/paper_files/paper/2022/hash/0378c7692da36807bdec87ab043cdadc-Abstract-Datasets_and_Benchmarks.html}

\phantomsection\label{_Ref9}{}{[}\hyperref[_Ref9]{9}{]} McElfresh, D.; Khandagale, S.; Valverde, J.; Prasad C, V.; Ramakrishnan, G.; Goldblum, M.; White, C. When do neural nets outperform boosted trees on tabular data? \emph{Advances in Neural Information Processing Systems} \textbf{2023}, \emph{36}, 76336--76369. \url{https://proceedings.neurips.cc/paper_files/paper/2023/hash/f06d5ebd4ff40b40dd97e30cee632123-Abstract-Datasets_and_Benchmarks.html}

\phantomsection\label{_Ref10}{}{[}\hyperref[_Ref10]{10}{]} Borisov, V.; Leemann, T.; Seßler, K.; Haug, J.; Pawelczyk, M.; Kasneci, G. Deep neural networks and tabular data: A survey. \emph{IEEE Transactions on Neural Networks and Learning Systems} \textbf{2024}, \emph{35}(6), 7499--7519. \url{https://doi.org/10.1109/TNNLS.2022.3229161}

\phantomsection\label{_Ref11}{}{[}\hyperref[_Ref11]{11}{]} Müller, S.; Hollmann, N.; Pineda Arango, S.; Grabocka, J.; Hutter, F. Transformers can do Bayesian inference. \emph{International Conference on Learning Representations}. 2022. \url{https://openreview.net/forum?id=KSugKcbNf9}

\phantomsection\label{_Ref12}{}{[}\hyperref[_Ref12]{12}{]} Hollmann, N.; Müller, S.; Eggensperger, K.; Hutter, F. TabPFN: A transformer that solves small tabular classification problems in a second. \emph{International Conference on Learning Representations}. 2023. \url{https://openreview.net/forum?id=cp5PvcI6w8_}

\phantomsection\label{_Ref13}{}{[}\hyperref[_Ref13]{13}{]} Hollmann, N.; Müller, S.; Purucker, L.; Krishnakumar, A.; Körfer, M.; Hoo, S.B.; Schirrmeister, R.T.; Hutter, F. Accurate predictions on small data with a tabular foundation model. \emph{Nature} \textbf{2025}, \emph{637}(8045), 319--326. \url{https://doi.org/10.1038/s41586-024-08328-6}

\phantomsection\label{_Ref14}{}{[}\hyperref[_Ref14]{14}{]} Grinsztajn, L.; Flöge, K.; Key, O.; Birkel, F.; Jund, P.; et al. TabPFN-3: Technical report. \emph{arXiv} \textbf{2026}, arXiv:2605.13986. \url{https://doi.org/10.48550/arXiv.2605.13986}

\phantomsection\label{_Ref15}{}{[}\hyperref[_Ref15]{15}{]} Hegselmann, S.; Buendia, A.; Lang, H.; Agrawal, M.; Jiang, X.; Sontag, D. TabLLM: Few-shot classification of tabular data with large language models. \emph{Proceedings of the 26th International Conference on Artificial Intelligence and Statistics} \textbf{2023}, \emph{206}, 5549--5581. \url{https://proceedings.mlr.press/v206/hegselmann23a.html}

\phantomsection\label{_Ref16}{}{[}\hyperref[_Ref16]{16}{]} Feuer, B.; Schirrmeister, R.T.; Cherepanova, V.; Hegde, C.; Hutter, F.; Goldblum, M.; Cohen, N.; White, C. TuneTables: Context optimization for scalable prior-data fitted networks. \emph{Advances in Neural Information Processing Systems} \textbf{2024}, \emph{37}, 83430--83464. \url{https://doi.org/10.52202/079017-2654}

\phantomsection\label{_Ref17}{}{[}\hyperref[_Ref17]{17}{]} Qu, J.; Holzmüller, D.; Varoquaux, G.; Le Morvan, M. TabICL: A tabular foundation model for in-context learning on large data. \emph{Proceedings of the 42nd International Conference on Machine Learning} \textbf{2025}, \emph{267}, 50817--50847. \url{https://proceedings.mlr.press/v267/qu25d.html}

\phantomsection\label{_Ref18}{}{[}\hyperref[_Ref18]{18}{]} Rubin, D.B. Inference and missing data. \emph{Biometrika} \textbf{1976}, \emph{63}(3), 581--592. \url{https://doi.org/10.1093/biomet/63.3.581}

\phantomsection\label{_Ref19}{}{[}\hyperref[_Ref19]{19}{]} van Buuren, S.; Groothuis-Oudshoorn, K. mice: Multivariate imputation by chained equations in R. \emph{Journal of Statistical Software} \textbf{2011}, \emph{45}(3), 1--67. \url{https://doi.org/10.18637/jss.v045.i03}

\phantomsection\label{_Ref20}{}{[}\hyperref[_Ref20]{20}{]} Mazumder, R.; Hastie, T.; Tibshirani, R. Spectral regularization algorithms for learning large incomplete matrices. \emph{Journal of Machine Learning Research} \textbf{2010}, \emph{11}, 2287--2322. \url{https://www.jmlr.org/papers/v11/mazumder10a.html}

\phantomsection\label{_Ref21}{}{[}\hyperref[_Ref21]{21}{]} Stekhoven, D.J.; Bühlmann, P. MissForest---non-parametric missing value imputation for mixed-type data. \emph{Bioinformatics} \textbf{2012}, \emph{28}(1), 112--118. \url{https://doi.org/10.1093/bioinformatics/btr597}

\phantomsection\label{_Ref22}{}{[}\hyperref[_Ref22]{22}{]} Ivanov, O.; Figurnov, M.; Vetrov, D. Variational autoencoder with arbitrary conditioning. \emph{International Conference on Learning Representations}. 2019. \url{https://openreview.net/forum?id=SyxtJh0qYm}

\phantomsection\label{_Ref23}{}{[}\hyperref[_Ref23]{23}{]} Mattei, P.-A.; Frellsen, J. MIWAE: Deep generative modelling and imputation of incomplete data sets. \emph{Proceedings of the 36th International Conference on Machine Learning} \textbf{2019}, \emph{97}, 4413--4423. \url{https://proceedings.mlr.press/v97/mattei19a.html}

\phantomsection\label{_Ref24}{}{[}\hyperref[_Ref24]{24}{]} Nazábal, A.; Olmos, P.M.; Ghahramani, Z.; Valera, I. Handling incomplete heterogeneous data using VAEs. \emph{Pattern Recognition} \textbf{2020}, \emph{107}, 107501. \url{https://doi.org/10.1016/j.patcog.2020.107501}

\phantomsection\label{_Ref25}{}{[}\hyperref[_Ref25]{25}{]} Yoon, J.; Jordon, J.; van der Schaar, M. GAIN: Missing data imputation using generative adversarial nets. \emph{Proceedings of the 35th International Conference on Machine Learning} \textbf{2018}, \emph{80}, 5689--5698. \url{https://proceedings.mlr.press/v80/yoon18a.html}

\phantomsection\label{_Ref26}{}{[}\hyperref[_Ref26]{26}{]} Muzellec, B.; Josse, J.; Boyer, C.; Cuturi, M. Missing data imputation using optimal transport. \emph{Proceedings of the 37th International Conference on Machine Learning} \textbf{2020}, \emph{119}, 7130--7140. \url{https://proceedings.mlr.press/v119/muzellec20a.html}

\phantomsection\label{_Ref27}{}{[}\hyperref[_Ref27]{27}{]} Jarrett, D.; Cebere, B.; Liu, T.; Curth, A.; van der Schaar, M. HyperImpute: Generalized iterative imputation with automatic model selection. \emph{Proceedings of the 39th International Conference on Machine Learning} \textbf{2022}, \emph{162}, 9916--9937. \url{https://proceedings.mlr.press/v162/jarrett22a.html}

\phantomsection\label{_Ref28}{}{[}\hyperref[_Ref28]{28}{]} Ipsen, N.B.; Mattei, P.-A.; Frellsen, J. not-MIWAE: Deep generative modelling with missing not at random data. \emph{International Conference on Learning Representations}. 2021. \url{https://openreview.net/forum?id=tu29GQT0JFy}

\phantomsection\label{_Ref29}{}{[}\hyperref[_Ref29]{29}{]} Le Morvan, M.; Josse, J.; Moreau, T.; Scornet, E.; Varoquaux, G. NeuMiss networks: Differentiable programming for supervised learning with missing values. \emph{Advances in Neural Information Processing Systems} \textbf{2020}, \emph{33}, 5980--5990. \url{https://proceedings.neurips.cc/paper_files/paper/2020/hash/42ae1544956fbe6e09242e6cd752444c-Abstract.html}

\phantomsection\label{_Ref30}{}{[}\hyperref[_Ref30]{30}{]} Ipsen, N.B.; Mattei, P.-A.; Frellsen, J. How to deal with missing data in supervised deep learning? \emph{International Conference on Learning Representations}. 2022. \url{https://openreview.net/forum?id=J7b4BCtDm4}

\phantomsection\label{_Ref31}{}{[}\hyperref[_Ref31]{31}{]} Du, T.; Melis, M.; Wang, T. ReMasker: Imputing tabular data with masked autoencoding. \emph{International Conference on Learning Representations}, 9002--9024. 2024. \url{https://proceedings.iclr.cc/paper_files/paper/2024/hash/258d234a229d1612a565f9d9a63e3e80-Abstract-Conference.html}

\phantomsection\label{_Ref32}{}{[}\hyperref[_Ref32]{32}{]} Gorla, A.; Wang, R.; Liu, Z.; An, U.; Sankararaman, S. CACTI: Leveraging copy masking and contextual information to improve tabular data imputation. \emph{Proceedings of the 42nd International Conference on Machine Learning} \textbf{2025}, \emph{267}, 20187--20225. \url{https://proceedings.mlr.press/v267/gorla25a.html}

\phantomsection\label{_Ref33}{}{[}\hyperref[_Ref33]{33}{]} Feitelberg, J.; Saha, D.; Choi, K.; Ahmad, Z.; Agarwal, A.; Dwivedi, R. TabImpute: Accurate and fast zero-shot missing-data imputation with a pre-trained transformer. \emph{arXiv} \textbf{2025}, arXiv:2510.02625v1. \url{https://arxiv.org/abs/2510.02625v1}

\phantomsection\label{_Ref34}{}{[}\hyperref[_Ref34]{34}{]} Papastergios, V.; Gounaris, A. Out in the wild: Investigating the impact of imperfect data on a tabular foundation model. \emph{14th International Workshop on Quality in Databases (QDB\textquotesingle25), VLDB 2025 Workshops}. 2025. \url{https://www.vldb.org/2025/Workshops/VLDB-Workshops-2025/QDB/QDB25_1.pdf}

\phantomsection\label{_Ref35}{}{[}\hyperref[_Ref35]{35}{]} Liu, T.; Fan, J.; Luo, Y.; Tang, N.; Li, G.; Du, X. Adaptive data augmentation for supervised learning over missing data. \emph{Proceedings of the VLDB Endowment} \textbf{2021}, \emph{14}(7), 1202--1214. \url{https://doi.org/10.14778/3450980.3450989}

\phantomsection\label{_Ref36}{}{[}\hyperref[_Ref36]{36}{]} Moreno-Torres, J.G.; Raeder, T.; Alaiz-Rodríguez, R.; Chawla, N.V.; Herrera, F. A unifying view on dataset shift in classification. \emph{Pattern Recognition} \textbf{2012}, \emph{45}(1), 521--530. \url{https://doi.org/10.1016/j.patcog.2011.06.019}

\phantomsection\label{_Ref37}{}{[}\hyperref[_Ref37]{37}{]} Sugiyama, M.; Krauledat, M.; Müller, K.-R. Covariate shift adaptation by importance weighted cross validation. \emph{Journal of Machine Learning Research} \textbf{2007}, \emph{8}, 985--1005. \url{https://www.jmlr.org/papers/v8/sugiyama07a.html}

\phantomsection\label{_Ref38}{}{[}\hyperref[_Ref38]{38}{]} Sun, Y.; Wang, X.; Liu, Z.; Miller, J.; Efros, A.A.; Hardt, M. Test-time training with self-supervision for generalization under distribution shifts. \emph{Proceedings of the 37th International Conference on Machine Learning} \textbf{2020}, \emph{119}, 9229--9248. \url{https://proceedings.mlr.press/v119/sun20b.html}

\phantomsection\label{_Ref39}{}{[}\hyperref[_Ref39]{39}{]} Wang, D.; Shelhamer, E.; Liu, S.; Olshausen, B.; Darrell, T. Tent: Fully test-time adaptation by entropy minimization. \emph{International Conference on Learning Representations}. 2021. \url{https://openreview.net/forum?id=uXl3bZLkr3c}

\phantomsection\label{_Ref40}{}{[}\hyperref[_Ref40]{40}{]} Lee, S. Mitigating label shift in tabular in-context learning via test-time posterior adjustment. \emph{arXiv} \textbf{2026}, arXiv:2605.04363. \url{https://doi.org/10.48550/arXiv.2605.04363}

\phantomsection\label{_Ref41}{}{[}\hyperref[_Ref41]{41}{]} Abdullah, M. Understanding context sampling in TabPFN on small tabular datasets. \emph{arXiv} \textbf{2026}, arXiv:2607.26628. \url{https://doi.org/10.48550/arXiv.2607.26628}

\phantomsection\label{_Ref42}{}{[}\hyperref[_Ref42]{42}{]} Vanschoren, J.; van Rijn, J.N.; Bischl, B.; Torgo, L. OpenML: Networked science in machine learning. \emph{SIGKDD Explorations} \textbf{2013}, \emph{15}(2), 49--60. \url{https://doi.org/10.1145/2641190.2641198}

\phantomsection\label{_Ref43}{}{[}\hyperref[_Ref43]{43}{]} Bischl, B.; Casalicchio, G.; Feurer, M.; Gijsbers, P.; Hutter, F.; Lang, M.; Mantovani, R.G.; van Rijn, J.N.; Vanschoren, J. OpenML benchmarking suites. \emph{Proceedings of the Neural Information Processing Systems Track on Datasets and Benchmarks}, 1. 2021. \url{https://datasets-benchmarks-proceedings.neurips.cc/paper/2021/hash/c7e1249ffc03eb9ded908c236bd1996d-Abstract-round2.html}

\phantomsection\label{_Ref44}{}{[}\hyperref[_Ref44]{44}{]} Spearman, C. The proof and measurement of association between two things. \emph{The American Journal of Psychology} \textbf{1904}, \emph{15}(1), 72--101. \url{https://doi.org/10.2307/1412159}

\phantomsection\label{_Ref45}{}{[}\hyperref[_Ref45]{45}{]} Murtagh, F.; Contreras, P. Algorithms for hierarchical clustering: An overview. \emph{WIREs Data Mining and Knowledge Discovery} \textbf{2012}, \emph{2}(1), 86--97. \url{https://doi.org/10.1002/widm.53}

\phantomsection\label{_Ref46}{}{[}\hyperref[_Ref46]{46}{]} Brodersen, K.H.; Ong, C.S.; Stephan, K.E.; Buhmann, J.M. The balanced accuracy and its posterior distribution. \emph{Proceedings of the 20th International Conference on Pattern Recognition}, 3121--3124. 2010. \url{https://doi.org/10.1109/ICPR.2010.764}

\phantomsection\label{_Ref47}{}{[}\hyperref[_Ref47]{47}{]} Hand, D.J.; Till, R.J. A simple generalisation of the area under the ROC curve for multiple class classification problems. \emph{Machine Learning} \textbf{2001}, \emph{45}(2), 171--186. \url{https://doi.org/10.1023/A:1010920819831}

\phantomsection\label{_Ref48}{}{[}\hyperref[_Ref48]{48}{]} Naeini, M.P.; Cooper, G.F.; Hauskrecht, M. Obtaining well calibrated probabilities using Bayesian binning. \emph{Proceedings of the AAAI Conference on Artificial Intelligence} \textbf{2015}, \emph{29}(1), 2901--2907. \url{https://doi.org/10.1609/aaai.v29i1.9602}

\phantomsection\label{_Ref49}{}{[}\hyperref[_Ref49]{49}{]} Guo, C.; Pleiss, G.; Sun, Y.; Weinberger, K.Q. On calibration of modern neural networks. \emph{Proceedings of the 34th International Conference on Machine Learning} \textbf{2017}, \emph{70}, 1321--1330. \url{https://proceedings.mlr.press/v70/guo17a.html}

\phantomsection\label{_Ref50}{}{[}\hyperref[_Ref50]{50}{]} Demšar, J. Statistical comparisons of classifiers over multiple data sets. \emph{Journal of Machine Learning Research} \textbf{2006}, \emph{7}, 1--30. \url{https://www.jmlr.org/papers/v7/demsar06a.html}

\phantomsection\label{_Ref51}{}{[}\hyperref[_Ref51]{51}{]} Bengio, Y.; Grandvalet, Y. No unbiased estimator of the variance of K-fold cross-validation. \emph{Journal of Machine Learning Research} \textbf{2004}, \emph{5}, 1089--1105. \url{https://www.jmlr.org/papers/v5/grandvalet04a.html}

\phantomsection\label{_Ref52}{}{[}\hyperref[_Ref52]{52}{]} Wilcoxon, F. Individual comparisons by ranking methods. \emph{Biometrics Bulletin} \textbf{1945}, \emph{1}(6), 80--83. \url{https://doi.org/10.2307/3001968}

\phantomsection\label{_Ref53}{}{[}\hyperref[_Ref53]{53}{]} Efron, B. Bootstrap methods: Another look at the jackknife. \emph{The Annals of Statistics} \textbf{1979}, \emph{7}(1), 1--26. \url{https://doi.org/10.1214/aos/1176344552}

\end{document}